%% file: main.tex
\pdfoutput=1 
\documentclass[10pt,letterpaper]{article}

\usepackage[preprint]{tmlr}
\usepackage[T1]{fontenc}
\usepackage[utf8]{inputenc}
\usepackage{microtype}
\usepackage{graphicx}
\usepackage{booktabs}
\usepackage{tabularx}
\usepackage{array}
\usepackage{amsmath}
\usepackage{amssymb}
\usepackage{pifont}
\usepackage{enumitem}
\usepackage{placeins}
\usepackage{float}
\usepackage{hyperref}
\hypersetup{hidelinks,
  pdftitle={MISROUTE: Calibrated Evaluation of User-Conditioned Tool-Use Trajectories},
  pdfauthor={Xinyu Qin, Hanjun Luo, Siyi Li, Jiatai Huang, Zhiao Jia, Yiyu Cai, Lu Wang}}

\newcommand{\bench}{MISROUTE}
\newcommand{\panelref}[2]{\hyperref[#1]{Figure~\ref*{#1}.#2}}

\title{MISROUTE: Calibrated Evaluation of User-Conditioned \mbox{Tool-Use} Trajectories$^{\ddagger}$}
\author{Xinyu Qin$^{1}$\thanks{Equal contribution.}\ \quad Hanjun Luo$^{2*}$\quad Siyi Li$^{3*}$\quad Jiatai Huang$^{1}$\quad Zhiao Jia$^{1}$\quad Yiyu Cai$^{3}$\quad Lu Wang$^{1}$\thanks{Corresponding author.}\\[3pt]
\normalfont\small $^{1}$Baylor University, United States\quad $^{2}$New York University Abu Dhabi, United Arab Emirates\\
$^{3}$Nanyang Technological University, Singapore\\[3pt]
\footnotesize\texttt{Xinyu\_Qin1@baylor.edu}\quad \texttt{hl6266@nyu.edu}\quad \texttt{siyi003@e.ntu.edu.sg}\quad \texttt{Jiatai\_Huang1@baylor.edu}\\
\texttt{Zhiao\_Jia1@baylor.edu}\quad \texttt{myycai@ntu.edu.sg}\quad \texttt{Lu\_Wang@baylor.edu}}

\begin{document}
\maketitle
{\renewcommand{\thefootnote}{\fnsymbol{footnote}}\footnotetext[3]{Generative AI tools were used to assist with manuscript wording, presentation, and revision planning. The authors reviewed the AI-assisted material, verified the scientific claims and numerical results, and take responsibility for the final manuscript.}}

\begingroup
\setlength{\textfloatsep}{4.5pt plus 2pt minus 1pt}
\setlength{\floatsep}{4.5pt plus 2pt minus 1pt}
\setlength{\intextsep}{4.5pt plus 2pt minus 1pt}
\setlength{\abovecaptionskip}{5pt}
\begin{abstract}
Tool-using agents can achieve equivalent outcomes through different tool-call routes, making process-level evaluation complementary to outcome scoring. Comparing their tool-call routes directly also misleads, because an agent already varies its route when the same context is repeated. We introduce \bench{}, an evaluation protocol that pairs a two one-sided equivalence test on official reward with \emph{route excess}, the route distance between two user-language conditions minus the distance between neutral repeats of the same matched context. Route excess is computed over tool names, canonical arguments, and functional stages and checked against permutation nulls, alternative baselines, and \textbf{705} analytic specifications. In a prespecified five-condition study on $\tau^2$-Bench with \textbf{36} tasks, \textbf{3} open-weight models, and \textbf{2,680} valid episodes, the primary contrast between urgency-marked and matched-neutral wording establishes pooled reward equivalence within a \textbf{$\pm$5} percentage-point margin. Tool-use routes nevertheless separate beyond neutral drift at all three levels, at \textbf{1.36}--\textbf{1.40} times the neutral baseline, even among pairs that end in the same database state. Neutral drift alone accounts for \textbf{72}--\textbf{74\%} of the raw cross-condition distance, so an uncalibrated comparison would mostly measure repetition noise. The shift relocates the most frequent route without a significant change in dispersion, and \textbf{91.5\%} of divergent pairs involving a write separate at or before the first write. The joint gate combines reward equivalence with detected route separation. A separate upper-bound criterion assesses bounded positive route excess. Calibrated route evaluation thus complements outcome scoring when auditing the evaluated tool-use trajectories. Code, task data, and de-identified traces will be made publicly available.
\end{abstract}

\input{sections/01_introduction}
\input{sections/02_related_work}

\input{sections/03_benchmark_design}
\input{sections/04_experimental_setup}

\input{sections/05_main_results}
\input{sections/06_practice}
\input{sections/limitations}
\input{sections/07_conclusion}
\endgroup

\linespread{1}\selectfont
\bibliographystyle{tmlr}
\bibliography{references}

\clearpage
\appendix
\input{sections/appendix}

\end{document}

%% file: sections/01_introduction.tex
\section{Introduction}
\label{sec:intro}

Tool-using large language model (LLM) agents now resolve customer requests by querying records, checking policies, and modifying databases \citep{yao2025taubench,barres2026tau2}. Their evaluations typically credit an episode by its final outcome, a binary reward that checks the terminal database state and the required communication. This measures task success while leaving differences in the execution process to complementary evaluation. Two runs that both earn reward may look up different entities, verify different facts, or stop at different points. These differences matter whenever an operator must reproduce, audit, or anticipate what an agent does.

Users also differ in how they write. The same request can arrive calm or urgent, and changes in wording or in simulated user traits are known to shift model outputs and agent success \citep{sclar2024quantifying,he2026impatient}. Whether a wording change preserves reward and whether it preserves the execution process are distinct evaluation questions. Reward can stay constant while the agent takes a different route to the same credited state, and an outcome evaluator is built to give both routes the same score.

\begin{figure}[!ht]\small\setlength{\parskip}{0pt}
  \centering
  \includegraphics[width=\textwidth]{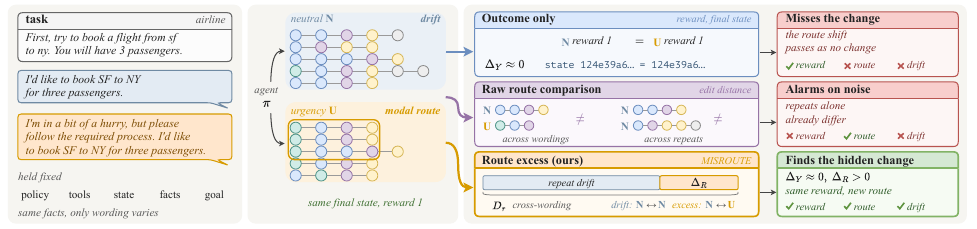}
  \caption{\small Outcome scoring and calibrated route comparison capture complementary aspects of agent behavior. For one task in two wordings, outcome scoring sees equal reward, raw comparison flags drift that neutral repeats already show, and route excess measures the distance beyond it. Only the urgency prefix is verbatim.}
  \label{fig:teaser}
\end{figure}

Measuring such a route change is harder than comparing trajectories. Agents follow different valid routes even when the same context is repeated, since sampling and serving are nondeterministic \citep{atil2025nondeterminism}, so a nonzero distance between conditions may only reflect this background drift. Unchanged reward also needs affirmative evidence, because a nonsignificant difference does not establish equivalence \citep{lakens2018equivalence}. We therefore compare each condition with the drift of the agent itself. We call the resulting quantity \textbf{\textit{Route Excess}}, \textit{the distance between tool-call routes under two conditions minus the distance between repeated runs of the neutral condition in the same matched context}. A positive route excess means that the condition separates routes beyond ordinary run-to-run drift. Figure~\ref{fig:teaser} contrasts this reading with outcome-only scoring and raw route comparison on the same runs.

We introduce \bench{}, an evaluation protocol that pairs a two one-sided equivalence test on official reward with route excess over three route representations, namely tool names, tool calls with canonical arguments, and functional stages. We apply it in a prespecified five-condition study on $\tau^2$-Bench with \textbf{36} airline and retail tasks, \textbf{3} open-weight models, \textbf{5} seeds, and \textbf{2,680} valid episodes. The primary wording contrast establishes pooled reward equivalence within a \textbf{$\pm$5} percentage-point margin, yet route excess is positive at all three levels, with cross-condition distances \textbf{1.36}--\textbf{1.40} times the neutral baseline. The separation persists among pairs with identical terminal states and across \textbf{705} analytic specifications. It reflects a relocated modal route at near-constant dispersion, with 91.5\% of divergent pairs involving a write separating at or before the first write. Our contributions are summarized as follows:

\begin{itemize}[leftmargin=1.6em, labelsep=0.5em, topsep=0.2em, partopsep=0pt, parsep=0pt, itemsep=0.15em]
\item[\ding{182}] \textbf{\textit{Calibrated Protocol.}} We introduce \bench{}, an evaluation protocol that jointly tests reward equivalence and route excess against a matched neutral-repeat baseline, supported by full-pipeline permutation nulls, alternative baselines, and specification curves.
\item[\ding{183}] \textbf{\textit{Controlled Study.}} We run a prespecified study of \textbf{5} user-language conditions over \textbf{36} tasks, \textbf{3} models, and \textbf{5} seeds, and release the tasks, evaluator, analysis code, and \textbf{2,680} de-identified traces.
\item[\ding{184}] \textbf{\textit{Empirical Insights.}} We show that the primary wording contrast preserves pooled reward while relocating tool routes, that the shift survives matched outcomes and final states, and that the protocol turns it into concrete regression and audit targets.
\end{itemize}

%% file: sections/02_related_work.tex
\section{Related Work}
\label{sec:related}

\paragraph{Outcome and trajectory evaluation of tool agents.}
Interactive agent benchmarks score whether an agent completes a task. AgentBench evaluates LLMs across eight interactive environments \citep{liu2024agentbench}, AppWorld checks app states with unit tests that admit different ways of completing a task \citep{trivedi2024appworld}, ToolSandbox adds stateful conversational tool use \citep{lu2025toolsandbox}, and BFCL extends function-calling evaluation to multi-turn agentic settings \citep{patil2025bfcl}. A second line examines the execution itself. T-Eval and ACEBench score tool calls step by step against reference traces \citep{chen2024teval,chen2025acebench}, AgentBoard credits partial progress toward subgoals \citep{ma2024agentboard}, Agent-as-a-Judge grades intermediate steps with an agentic judge \citep{zhuge2025agentjudge}, AgentDiagnose and TRAJECT-Bench diagnose trajectory competencies \citep{ou2025agentdiagnose,he2026trajectbench}, and canonical-path analysis links run-to-run deviation to failure \citep{lee2026canonical}. However, these methods judge a trajectory against a reference or a quality criterion, and none of them asks whether a change in user input moves routes beyond what repetition alone produces. \bench{} compares routes across conditions within matched contexts and subtracts the neutral repeat distance, so a route difference counts only when it exceeds this drift, without any reference trajectory.

\paragraph{User language and behavioral sensitivity.}
How a request is phrased carries social meaning \citep{brown1987politeness,danescu2013politeness}, and language models respond to it. Politeness strategies differ between humans and models \citep{zhao2025politeness}, emotional stimuli change task performance \citep{li2023emotionprompt}, models shift answers toward stated user views \citep{sharma2024sycophancy}, and benign reformulations of instructions change accuracy and model rankings \citep{lu2022fantastically,mizrahi2024state}. In agents, task-irrelevant persuasion alters later search behavior \citep{jeong2026persuasion}, environmental pressure leads agents to trade safety for task progress \citep{jiang2026pressure}, adversarial users push policy-adherent agents into violations \citep{nakash2025effective}, and user values injected as personas steer the action trajectories of GUI agents \citep{gebreegziabher2026behavioral}. Contextual biases injected into candidate options mislead recommendation agents \citep{tang2026biasrecbench}, a change to the decision context itself, whereas a wording condition leaves the request and its facts unchanged. However, these studies report a change in outcome, accuracy, compliance, or uncalibrated behavior counts, so a condition that leaves the outcome intact either registers as no effect or cannot be told apart from repeat variation. \bench{} targets this case. It first establishes that reward is practically unchanged and then measures how far routes move beyond the drift of the agent itself.

\paragraph{Variance-aware and equivalence-based evaluation.}
Comparisons between models or settings are only as reliable as their account of noise. Benchmark results vary with data sampling, initialization, and hyperparameters \citep{bouthillier2021variance}, LLM benchmark scores vary across training seeds \citep{madaan2024variance}, and evaluation data call for clustered and paired standard errors \citep{miller2024errorbars}. Significance testing in NLP has well-documented pitfalls \citep{dror2018hitchhiker,ulmer2022deep}, $\tau$-bench measures reliability as consistency across repeated trials \citep{yao2025taubench}, and specification curves and multiverse analyses report how a conclusion depends on analytic choices \citep{simonsohn2020specification,steegen2016multiverse}. Equivalence testing supplies affirmative evidence that an effect lies within a declared margin \citep{lakens2018equivalence}. However, this literature treats run-to-run variation as noise around a scalar score and offers no baseline for comparing structured action sequences. \bench{} turns repeat variation into the reference distribution for routes and pairs this baseline with task-clustered inference, full-pipeline permutation nulls, and a specification curve over route representations and distances. Table~\ref{tab:positioning} places \bench{} among the closest evaluation approaches.

\begin{table}[!ht]\renewcommand{\arraystretch}{.90}\small\setlength{\parskip}{0pt}
\centering
\caption{\small Only \bench{} combines a condition contrast, a repeat baseline, and an equivalence test. \ding{51} supported, $\circ$ partly supported, \ding{55} not supported. A repeat baseline uses run-to-run distance under the same condition, and a gold-free method needs no reference trajectory.}
\label{tab:positioning}
\small
\setlength{\tabcolsep}{8pt}
\begin{tabular}{@{}lcccccc@{}}
\toprule
\textbf{Approach} & \textbf{Outcome} & \textbf{Trajectory} & \textbf{\shortstack{Condition\\contrast}} & \textbf{\shortstack{Repeat\\baseline}} & \textbf{\shortstack{Equivalence\\test}} & \textbf{Gold-free} \\
\midrule
$\tau^2$-Bench & \ding{51} & $\circ$ & \ding{55} & \ding{55} & \ding{55} & $\circ$ \\
T-Eval, ACEBench & $\circ$ & \ding{51} & \ding{55} & \ding{55} & \ding{55} & \ding{55} \\
TRAJECT-Bench & \ding{51} & \ding{51} & $\circ$ & \ding{55} & \ding{55} & \ding{55} \\
AgentDiagnose & \ding{55} & \ding{51} & \ding{55} & \ding{55} & \ding{55} & \ding{51} \\
Agent-as-a-Judge & \ding{51} & \ding{51} & \ding{55} & \ding{55} & \ding{55} & \ding{51} \\
Canonical-path analysis & \ding{51} & \ding{51} & \ding{55} & $\circ$ & \ding{55} & \ding{51} \\
Persuasion propagation & \ding{51} & \ding{51} & \ding{51} & \ding{55} & \ding{55} & \ding{51} \\
$\tau$-Trait & \ding{51} & \ding{55} & \ding{51} & \ding{55} & \ding{55} & \ding{51} \\
GUI value personas & \ding{51} & \ding{51} & \ding{51} & \ding{55} & \ding{55} & \ding{51} \\
\midrule
\textbf{\bench{}} & \ding{51} & \ding{51} & \ding{51} & \ding{51} & \ding{51} & \ding{51} \\
\bottomrule
\end{tabular}
\end{table}

%% file: sections/03_benchmark_design.tex
\section{The MISROUTE Protocol}
\label{sec:benchmark}

\begin{figure}[!ht]\small\setlength{\parskip}{0pt}
  \centering
  \includegraphics[width=\textwidth]{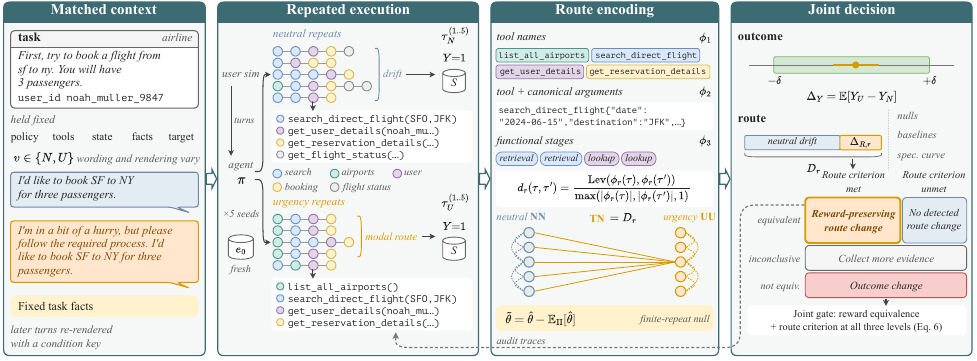}
  \caption{\small Overview of \bench{}. Within a matched context, the contrast varies user-message wording and rendering. Repeated runs yield neutral and urgency route sets encoded at three levels, and the joint decision combines reward equivalence with route excess above neutral drift. First calls come from an audited pair.}
  \label{fig:framework}
\end{figure}

\bench{} asks whether a user-language condition moves tool-call routes beyond ordinary repetition while the credited outcome stays practically unchanged. It combines an equivalence test on official reward with route excess, computed over three route representations, and Figure~\ref{fig:framework} summarizes the protocol. Its only reference is the agent itself, since neutral repeats of the same matched context supply the drift that a condition must exceed, and no reference trajectory or quality criterion is needed, so the protocol applies to any agent that can be run repeatedly.

\subsection{Matched Contexts}
\label{ssec:protocol}

A matched context fixes the agent model, the task, the initial environment state, the available tools, the system and domain policy, and the user simulator configuration with its task facts. The contrast varies user-message wording and rendering. Under a language condition $v$, an episode yields a route $\tau_v=(a_1,\ldots,a_k)$ of tool calls, an official reward $Y_v$, and a final state $S_v$. A treatment condition applies a language manipulation such as urgency marking, and the matched-neutral condition renders the same content plainly. The contrast therefore covers the complete condition-specific interaction, from the first user turn to the later rendered replies.

\subsection{From Outcome Scores to Route Excess}
\label{ssec:process}

With $U$ the treatment and $N$ matched neutral, a representation map $\phi_r$ turns a route into a sequence of symbols, and two routes are compared by the normalized Levenshtein distance \citep{levenshtein1966binary}
\begin{equation}
d_r(\tau,\tau')=\frac{\mathrm{Lev}\bigl(\phi_r(\tau),\phi_r(\tau')\bigr)}{\max\bigl(|\phi_r(\tau)|,|\phi_r(\tau')|,1\bigr)}\in[0,1].
\label{eq:distance}
\end{equation}

\textbf{Outcome-only evaluation.} Current tool-agent evaluation compares conditions by their credited outcome,
\begin{equation}
\Delta_Y=E[Y_U-Y_N].
\label{eq:outcome}
\end{equation}
It reveals \emph{whether} the outcome changed, yet conditions with $\Delta_Y=0$ may reach it by different routes.

\textbf{Raw route comparison.} Comparing routes directly measures the cross-condition distance
\begin{equation}
D_r=E[d_r(\tau_U,\tau_N)].
\label{eq:raw}
\end{equation}
It registers route differences but has no condition-free zero, since two neutral runs of the same context already choose different searches, repeat a check, or stop after different evidence.

\textbf{Route excess.} \bench{} subtracts this background from the raw distance,
\begin{equation}
\Delta_{R,r}=D_r-E[d_r(\tau_{N_i},\tau_{N_j})].
\label{eq:process}
\end{equation}
$D_r$ is the treatment--neutral (TN) distance, and the subtracted term is the neutral--neutral (NN) distance, which we refer to as neutral drift. A positive $\Delta_{R,r}$ means that the condition separates routes beyond ordinary run-to-run drift. Route excess measures separation, and whether either route is better remains a question for task-specific outcome and policy metrics.

\bench{} reads route excess jointly with affirmative evidence that $\Delta_Y$ is negligible. We estimate $\Delta_Y$ as the mean $\hat\Delta_Y$ of the task-level contrasts over the task set $\mathcal{T}$ and test equivalence at margin $\delta=0.05$ on the binary reward scale with paired two one-sided tests (TOST) \citep{lakens2018equivalence}, each a one-sided $t$-test on the task contrasts with $|\mathcal{T}|-1$ degrees of freedom. Equivalence holds only when both tests reject at $0.05$ ($p_{\mathrm{TOST}}<0.05$) and the 90\% task-bootstrap confidence interval (CI) of $\Delta_Y$ lies inside $(-\delta,\delta)$.

Within each matched cell, every treatment run is compared with every available neutral repeat, and the distances are averaged into one TN record. The NN baseline uses all unordered pairs of neutral repeats in the same cell. With $\bar d^{\,TN}_{t,r}$ and $\bar d^{\,NN}_{t,r}$ the means of these records within task $t$, the estimator weights every task equally,
\begin{equation}
\hat\Delta_{R,r}=\frac{1}{|\mathcal{T}|}\sum_{t\in\mathcal{T}}\bigl(\bar d^{\,TN}_{t,r}-\bar d^{\,NN}_{t,r}\bigr).
\label{eq:estimator}
\end{equation}
Bootstrap intervals resample tasks, sign-flip tests flip the task effects independently, and Benjamini--Hochberg (BH) correction covers the three representations. We write BH-adjusted $p$-values as $q$.

\subsection{Route Representations}
\label{ssec:representations}

The map $\phi_r$ takes three forms. \textbf{Tool names} record which tools are called and in which order. \textbf{Tool + canonical arguments} add JSON-serialized arguments with sorted keys and preserved list order, so the same tool called with different parameters counts as a different step. \textbf{Functional stages} map each call to retrieval, entity lookup, verification, mutation, post-write verification, recovery, or communication, with an unknown label for unassigned calls, and thus register a reordering of functions independent of tool identity. Agreement across levels indicates a broad route shift, and disagreement localizes it. Appendix~\ref{app:metrics} gives the full definitions.

\subsection{Joint Decision Rule}
\label{ssec:gate}

\bench{} flags a condition as a reward-preserving route change only when both parts hold,
\begin{equation}
G=\mathbf{1}\bigl[p_{\mathrm{TOST}}<0.05\ \wedge\ \mathrm{CI}_{90}(\Delta_Y)\subset(-\delta,\delta)\bigr]\cdot\prod_{r}\mathbf{1}\bigl[\mathrm{CI}_{95}(\Delta_{R,r})>0\ \wedge\ q_r<0.05\bigr].
\label{eq:gate}
\end{equation}
Equivalent reward with significant positive excess across all three representations marks a reward-preserving route change. When the route criterion is not met, the route-side decision is no detected route change. Affirmative evidence of bounded positive excess requires a separate upper-bound criterion. A reward interval that crosses an equivalence boundary is inconclusive, and one that lies wholly outside the equivalence margin signals an outcome change beyond that margin. The additional criterion requires the one-sided 95\% task-bootstrap upper bound on excess to fall below 0.25 times neutral drift for each representation, with drift estimated on the same data and treated as fixed (Appendix~\ref{app:newR}).

Route-level summaries such as the share of runs that follow the most frequent neutral route are biased when each cell holds only a few repeats. \bench{} therefore reports every such statistic $\hat\theta$ net of its exact finite-repeat null,
\begin{equation}
\tilde\theta=\hat\theta-\frac{1}{|\Pi|}\sum_{\pi\in\Pi}\hat\theta(\pi),
\label{eq:calibration}
\end{equation}
where $\Pi$ enumerates all allocations of the runs in a cell to the two conditions with the observed group sizes. A calibrated effect of zero thus means no more change than relabeling the same runs would produce.

%% file: sections/04_experimental_setup.tex
\section{Experimental Setup}
\label{sec:setup}

\paragraph{Environment and tasks.}
We use the official base split of $\tau^2$-Bench 1.0.0 \citep{barres2026tau2}, pinned to upstream commit \texttt{ddc66a7}. The sample contains \textbf{18} airline and \textbf{18} retail tasks. Of these, 10 are read-only, 10 require a single mutation, and 16 are compound, so 26 require a confirmed state change. Every episode starts from a fresh environment, and the official evaluator scores the complete trace. Two parsing adaptations keep malformed tool calls as recorded agent errors and leave evaluator and orchestrator semantics unchanged. Appendix~\ref{app:configuration} details the configuration, and Appendix~\ref{app:tasks} lists the tasks.

\paragraph{Conditions.}
The study executes five conditions, namely native cooperative interaction, matched neutral, first-turn urgency, adaptive urgency, and adaptive frustration. The primary contrast, fixed before execution, compares first-turn urgency with matched neutral. Both conditions share a user controller that is blind to the condition and holds facts, authorization, and policy fixed. The urgency first turn prepends a fixed hurry prefix to the same payload, and later user replies follow a deterministic condition-specific rendering. Table~\ref{tab:design} lists what the two conditions hold fixed and what they vary, and audits the rendered messages. The first-turn semantic content agrees in 97.0\% of exact-seed pairs, while 76.3\% of later turns with the same content are worded differently, so the estimand covers this whole wording and rendering bundle. The bundle does not lengthen the dialogue, since both conditions have a median of five user messages per episode and urgency adds 12\% to the median user text. The remaining conditions serve the regression test in Section~\ref{sec:practice}.

\begin{table}[!ht]\renewcommand{\arraystretch}{.90}\small\setlength{\parskip}{0pt}
\centering
\caption{\small The primary contrast varies user-message wording and rendering under matched task, environment, policy, and controller configurations. The audit column counts first turns with equal payloads among the 536 exact-seed pairs and reworded later turns among those with equal payloads.}
\label{tab:design}
\small
\setlength{\tabcolsep}{4.6pt}
\begin{tabular}{@{}lllll@{}}
\toprule
\textbf{Dimension} & \textbf{Matched neutral} & \textbf{First-turn urgency} & \textbf{Audit} & \textbf{Fixed} \\
\midrule
Task goal and user facts & condition-blind controller & same controller & 520/536 payloads equal & \ding{51} \\
Authorization & task authorization & same & --- & \ding{51} \\
Domain policy & official policy & same & --- & \ding{51} \\
Initial database state & matched state hash & same & --- & \ding{51} \\
Available tools & domain tool set & same & --- & \ding{51} \\
Correct terminal state & official target & same & --- & \ding{51} \\
\midrule
First user turn & neutral rendering & hurry prefix + payload & --- & \ding{55} \\
Later user turns & neutral rendering key & condition-specific key & 328/430 reworded & \ding{55} \\
\bottomrule
\end{tabular}
\end{table}

\paragraph{Models and serving.}
We evaluate three open-weight models, Gemma-4-31B-it~\citep[Gemma-4;][]{gemma2026gemma4}, gpt-oss-120b~\citep[GPT-OSS;][]{openai2025gptoss}, and Mistral-Small-3.2-24B-Instruct-2506 \citep[Mistral-Small-3.2;][]{mistral2025small32}. All are served with vLLM at temperature 0 with request seeds 1000--1004, under the same system prompt, policy, and tool schemas in every condition. DeepSeek-V4.1-Flash \citep{deepseek2026v41flash} and GPT-5.4-nano \citep{openai2026gpt54nano} extend the model panel on a balanced 18-task subset under the same primary contrast, as Appendix~\ref{app:supplementary-models} details. A separate full-task evaluation uses DeepSeek-V4-Pro on all 36 tasks with four conditions and three repeats (Appendix~\ref{app:newU}).

\paragraph{Execution and sample.}
All \textbf{2,700} scheduled episodes, covering 36 tasks, 5 conditions, 3 models, and 5 seeds, were fixed before launch, as were the evaluator, the same-state resets, and the $\pm$5 percentage-point (pp) margin. Of these, \textbf{2,680} reached the evaluator with a reconstructable trace, and 20 Mistral-Small-3.2 episodes exceeded the context limit and enter the missingness analysis. The primary contrast contains 539 matched-neutral and 537 urgency episodes, which yield 537 TN records and 1,076 NN pairs. Appendix~\ref{app:reproducibility} lists software versions, bootstrap settings, and licenses. Conditions were executed in a fixed order within each model--task--seed block. The execution-order audit and sensitivity analyses are reported in Appendix~\ref{app:newS}.

%% file: sections/05_main_results.tex
\section{Same Reward, Different Route}
\label{sec:results}

Our key \textbf{\textit{Obs}}ervations on the primary urgency contrast are presented below.

\subsection{Routes Separate While Reward Holds}

Reward and route answer the joint gate in opposite ways on the primary contrast. Pooled reward stays within the margin, while routes separate at every representation level, even when outcomes and final states coincide.

\begin{figure}[!ht]\small\setlength{\parskip}{0pt}
  \centering
  \includegraphics[width=0.775\textwidth]{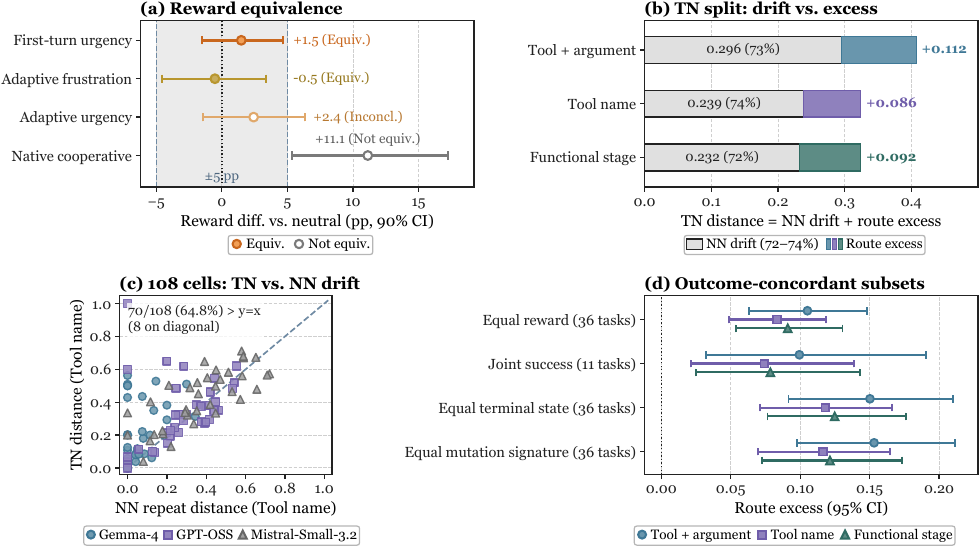}
  \caption{\small Reward holds while routes separate. (a) Reward difference from matched neutral with 90\% CIs and the $\pm$5 pp margin. (b) TN distance split into neutral drift and route excess. (c) TN against NN tool-name distance for the 108 model--task cells. (d) Route excess with 95\% CIs on outcome-concordant pairs.}
  \label{fig:main}
\end{figure}

\textbf{\textit{Obs.}\ding{182} The primary wording contrast establishes pooled reward equivalence.} As shown in Table~\ref{tab:overview} and \panelref{fig:main}{a}, task-balanced reward is \textbf{0.250} under matched neutral and \textbf{0.265} under urgency. The pooled difference of \textbf{+1.48} pp has a 90\% task-bootstrap CI of [$-$1.48, 4.63] pp, which lies inside the $\pm$5 pp margin, and TOST rejects effects beyond the margin at $p=\textbf{0.039}$. The pooled contrast establishes reward equivalence at $\pm$5 pp and $\pm$6 pp, with TOST p-values of .039 and .013. The narrower margins of $\pm$3 pp and $\pm$4 pp remain inconclusive (p = .219 and .101).

\input{tables/table1_design}

\textbf{\textit{Obs.}\ding{183} Routes separate beyond neutral drift at every representation level.} Table~\ref{tab:overview} shows positive route excess for all three representations, from \textbf{0.086} for tool names to \textbf{0.112} for canonical arguments, and every task-bootstrap CI lies above zero after BH correction. The baseline carries most of the raw distance of Eq.~(\ref{eq:raw}), since neutral repeats alone account for \textbf{0.239} of the \textbf{0.324} tool-name TN distance, so \textbf{\textit{an uncalibrated comparison would mostly measure repetition noise}}, as \panelref{fig:main}{b} shows. The excess is broad. Treatment--neutral distance exceeds neutral drift in \textbf{70} of the \textbf{108} model--task cells in \panelref{fig:main}{c}, and the excess is positive in 29--31 of the 36 tasks, and its interval stays above zero for every model and domain in Table~\ref{tab:strata}, including two further models run on a task subset. Arguments carry the largest excess, since parameter changes add to tool changes.

\begin{table}[!ht]\renewcommand{\arraystretch}{.90}\small\setlength{\parskip}{0pt}
\centering
\caption{\small Route excess by model and domain (A) and primary-model joint decisions at $\pm$5 pp (B). All route CIs in A are 95\% task-bootstrap intervals above zero. Supplementary models use 18 tasks and are not pooled, and domain contrasts are descriptive.}
\label{tab:strata}
\small
\setlength{\tabcolsep}{4.5pt}
\textbf{Panel A: Route excess by model and domain}\\[-1pt]
\begin{tabular}{@{}lrcccccc@{}}
\toprule
& & \multicolumn{2}{c}{\textbf{Tool + argument}} & \multicolumn{2}{c}{\textbf{Tool name}} & \multicolumn{2}{c}{\textbf{Functional stage}} \\
\cmidrule(lr){3-4}\cmidrule(lr){5-6}\cmidrule(l){7-8}
\textbf{Stratum} & \textbf{Tasks} & \textbf{Excess} & \textbf{95\% CI} & \textbf{Excess} & \textbf{95\% CI} & \textbf{Excess} & \textbf{95\% CI} \\
\midrule
Gemma-4 & 36 & 0.171 & [0.104,0.244] & 0.143 & [0.089,0.202] & 0.141 & [0.087,0.201] \\
GPT-OSS & 36 & 0.077 & [0.028,0.136] & 0.062 & [0.001,0.141] & 0.062 & [0.003,0.134] \\
Mistral-Small-3.2 & 36 & 0.087 & [0.026,0.158] & 0.051 & [0.010,0.094] & 0.073 & [0.012,0.148] \\
DeepSeek-V4.1-Flash & 18 & 0.032 & [0.013,0.051] & 0.022 & [0.007,0.038] & 0.029 & [0.011,0.047] \\
GPT-5.4-nano & 18 & 0.025 & [0.007,0.044] & 0.055 & [0.024,0.087] & 0.058 & [0.027,0.090] \\
\midrule
Airline & 18 & 0.152 & [0.092,0.211] & 0.108 & [0.059,0.157] & 0.121 & [0.067,0.178] \\
Retail & 18 & 0.072 & [0.029,0.118] & 0.063 & [0.018,0.117] & 0.062 & [0.017,0.114] \\
\bottomrule
\end{tabular}

\par\smallskip\begingroup\small\setlength{\tabcolsep}{3pt}\textbf{Panel B: Joint decisions for the three primary models}\\[-1pt]
\begin{tabular}{@{}lcccl@{}}
\toprule
\textbf{Model} & \shortstack{\textbf{Reward diff. (pp)}\\\textbf{[90\% CI]}} & \textbf{TOST p} & \shortstack{\textbf{Excess}\\\textbf{(arg/tool/stage)}} & \shortstack[l]{\textbf{Joint decision}\\\textbf{(reward / routes)}} \\
\midrule
Gemma-4 & $-$5.6 [$-$11.1, $-$1.1] & .570 & .171 / .143 / .141 & Inconclusive / separate \\
GPT-OSS & +5.0 [0.0, 11.1] & .500 & .077 / .062 / .062 & Inconclusive / separate \\
Mistral-Small-3.2 & +5.0 [1.1, 8.9] & .500 & .087 / .051 / .073 & Inconclusive / separate \\
\bottomrule\end{tabular}\par\endgroup\smallskip
\end{table}
Route excess is positive across all three representations for each primary model, while no individual primary model establishes reward equivalence at $\pm$5 pp. Opposite-signed reward differences contribute to the pooled result.

\textbf{\textit{Obs.}\ding{184} The separation persists when outcomes and final states match.} Of the 482 equal-reward pairs, 370 are joint failures and 112 are joint successes. Restricting pairs to equal reward, terminal state, or mutation signature, or to joint success keeps route excess positive for all three representations, as \panelref{fig:main}{d} and Appendix~\ref{app:same-outcome} show. Among pairs with identical reconstructed final-state hashes, tool-name excess rises to \textbf{0.118} with CI $[0.071,0.166]$. Among jointly successful runs, which span 11 tasks, tool-name excess is 0.074 with CI [0.021, 0.139] (q $<$ .03). Among joint failures, which span 30 tasks, it is 0.095 with CI [0.050, 0.144] (q $<$ .001). \textbf{\textit{Two runs can thus reach the same credited state through systematically different routes}}, which a final-state evaluator scores identically.

\subsection{Where Routes Separate}

Positive excess shows route separation under the primary wording contrast but leaves open how. Calibrated route summaries show whether executions spread out or settle on another recurrent route, and pair comparisons show where matched runs first part.

\begin{figure}[!ht]\small\setlength{\parskip}{0pt}
  \centering
  \includegraphics[width=0.846\textwidth]{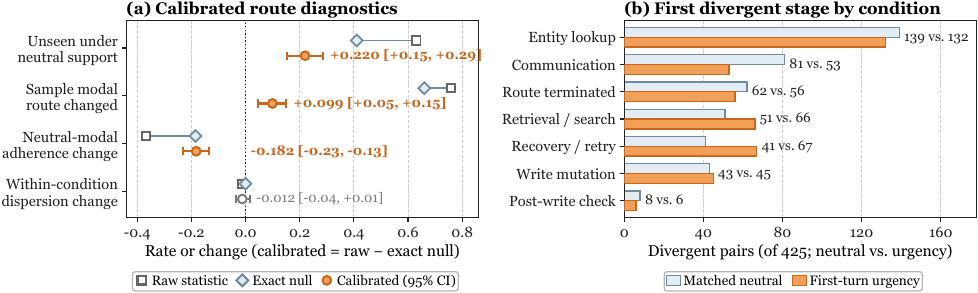}
  \caption{\small The primary wording contrast relocates the modal route, and routes most often part at an entity lookup. (a) Route diagnostics net of the exact finite-repeat null, with 95\% CIs. (b) Stage of the first divergent call in the 425 pairs whose tool-name sequences differ.}
  \label{fig:route-spec}
\end{figure}

\textbf{\textit{Obs.}\ding{185} The primary wording contrast relocates the modal route at near-constant dispersion.} Within each model--task cell, the neutral modal route is the most frequent exact tool-name sequence among neutral repeats. After the finite-repeat calibration of Eq.~(\ref{eq:calibration}), adherence to this route falls by \textbf{0.18} with CI $[-0.231,-0.134]$, entry into routes unseen among neutral repeats rises by \textbf{0.22}, and the sample modal route changes in a share of cells \textbf{0.10} above the null, as \panelref{fig:route-spec}{a} shows. Within-condition dispersion changes by only $-0.012$ with CI $[-0.037,0.015]$. \textbf{\textit{The primary wording contrast shifts recurrent routes without a significant change in within-condition dispersion.}}

\textbf{\textit{Obs.}\ding{186} Most write-involving divergent pairs part at or before the first write.} Of the 425 tool-name-divergent pairs, 190 involve no write. Among the 235 divergent pairs involving a write, 215 (91.5\%) first diverge at or before the first write, including 125 (53.2\%) strictly before it. \panelref{fig:route-spec}{b} shows that the first divergent call is most often an entity lookup. Of the \textbf{425} pairs whose tool-name sequences differ, only \textbf{9} reorder the same multiset of tools, and the others differ in which tools are called or how often. Edit composition agrees, with normalized insertion excess of \textbf{0.052} against substitution excess of \textbf{0.020}. The divergence timing and edit composition identify retrieval, verification, and the transition to writes as inspection targets. Appendix~\ref{app:route} gives the complete route analysis.

\subsection{Ruling Out Analytic Artifacts}
\label{sec:robustness}

\begin{figure}[!ht]\small\setlength{\parskip}{0pt}
  \centering
  \includegraphics[width=0.846\textwidth]{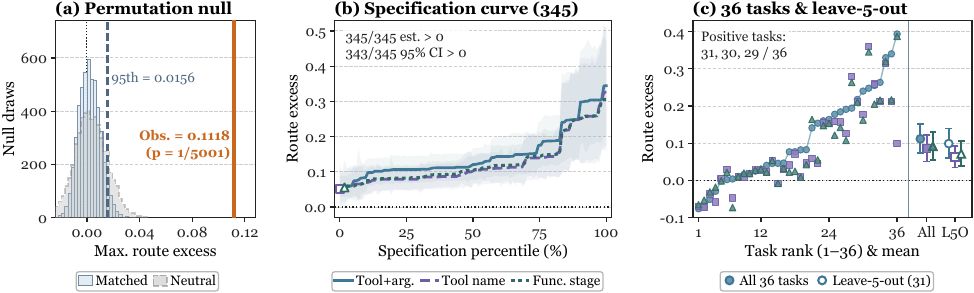}
  \caption{\small Route excess survives permutation nulls, specification changes, and task removal. (a) Maximum excess under 5,000 matched-label and neutral-only reallocations against the observed 0.1118. (b) The 345 bounded specifications with 95\% bands. (c) Task-level excess by rank, with all-task and leave-five-out means.}
  \label{fig:robust}
\end{figure}

\paragraph{Full-pipeline permutation nulls.}
If route excess arose from the analysis pipeline itself, relabeling runs within matched blocks would reproduce it. We reallocate labels within each matched block 5,000 times and rebuild the full pipeline, from TN and NN records to multiplicity correction, in every iteration. A second null splits neutral repeats into pseudo-conditions. The observed maximum excess of 0.1118 exceeds every replicate of the matched-label null shown in \panelref{fig:robust}{a}, whose 95th percentile is 0.0156, giving $p=1/5001$, and the neutral-only null places its 95th percentile at 0.0237. The interval-based joint criterion is met in only 26 and 30 of the 5,000 runs of the two nulls. Appendix~\ref{app:falsification} defines both constructions and their iteration counts.

\paragraph{Analytic choices.}
Route excess could depend on the chosen distance, the hand-defined stage taxonomy, or the aggregation. The 705 specifications of Appendix~\ref{app:specification} cross five representation families with raw and weighted edit distance, longest common subsequence, and order-free Jaccard distance, and with choices of normalization, duplicate handling, neutral pairing, aggregation, inclusion, and outcome restriction. All 705 estimates are positive and 703 intervals exclude zero, and \panelref{fig:robust}{b} shows the 345 bounded estimates of the three primary families. Free-text arguments raise a related concern, since the handoff summary is worded anew in every run, yet dropping it from the canonical representation leaves the argument-level excess at 0.116 with 95\% CI $[0.075,0.158]$.

\paragraph{Baselines and coverage.}
Table~\ref{tab:robustness} collects the remaining checks. The all-pairs baseline could favor cells with more neutral repeats, yet cell-level U-statistics, disjoint pairing, each of 1,000 random one-to-one matchings, and a symmetric construction all keep the three effects and their intervals positive, and the symmetric construction even raises them to 0.121, 0.092, and 0.096 because urgency repeats are slightly less dispersed. No small set of tasks drives the result either. Removing the five most influential tasks keeps all three intervals above zero, with effects of 0.099, 0.063, and 0.072, as \panelref{fig:robust}{c} shows, as do dropping incomplete cells, the Mistral-Small-3.2 runs behind the 20 context overflows, or the task that straddled a context-limit change. Collapsing the eight functional stages into information, write, and other keeps the stage excess at 0.082, so the result does not hinge on the fine taxonomy, and across all rows tool-name excess ranges from 0.048 on the 16 compound tasks to 0.108 on airline tasks. The domain subsets keep positive excess but not reward equivalence on 18 tasks each, so the equivalence claim holds for the pooled contrast. Appendix~\ref{app:missingness-detail} reports the coverage and missingness checks in full. Controlled simulations and trace-level injections further evaluate calibration and sensitivity to known route perturbations (Appendices~\ref{app:newO} and~\ref{app:newP}).

\begin{table}[!ht]\renewcommand{\arraystretch}{.90}\small\setlength{\parskip}{0pt}
\centering
\caption{\small Route excess stays positive under every alternative baseline, coverage restriction, and representation. The last two columns mark whether all three 95\% CIs lie above zero and whether reward stays equivalent at $\pm$5 pp. \panelref{fig:main}{d} reports the outcome-concordant subsets.}
\label{tab:robustness}
\footnotesize
\renewcommand{\arraystretch}{.89}
\setlength{\tabcolsep}{5pt}
\begin{tabular}{@{}llrrrcc@{}}
\toprule
\textbf{Family} & \textbf{Construction} & \textbf{Arg.} & \textbf{Tool} & \textbf{Stage} & \textbf{CIs $>0$} & \textbf{Reward equiv.} \\
\midrule
Neutral baseline & All-record primary & 0.112 & 0.086 & 0.092 & \ding{51} & \ding{51} \\
 & Equal-cell U-statistic & 0.112 & 0.086 & 0.092 & \ding{51} & \ding{51} \\
 & Disjoint neutral pairs & 0.113 & 0.084 & 0.090 & \ding{51} & \ding{51} \\
 & Symmetric cross-minus-within & 0.121 & 0.092 & 0.096 & \ding{51} & \ding{51} \\
 & 1,000 random matchings, center & 0.112 & 0.085 & 0.092 & \ding{51} & \ding{51} \\
\midrule
Coverage & Complete five-repeat cells & 0.117 & 0.090 & 0.097 & \ding{51} & \ding{51} \\
 & Common-minimum balanced & 0.116 & 0.089 & 0.096 & \ding{51} & \ding{51} \\
 & Without Mistral-Small-3.2 & 0.124 & 0.103 & 0.102 & \ding{51} & \ding{51} \\
 & Without the context-change task & 0.110 & 0.084 & 0.091 & \ding{51} & \ding{51} \\
 & Without five most influential tasks & 0.099 & 0.063 & 0.072 & \ding{51} & --- \\
 & 16 compound tasks & 0.091 & 0.048 & 0.070 & \ding{51} & \ding{51} \\
 & Airline tasks only & 0.152 & 0.108 & 0.121 & \ding{51} & \ding{55} \\
 & Retail tasks only & 0.072 & 0.063 & 0.062 & \ding{51} & \ding{55} \\
\midrule
Order-free & Tool-set Jaccard & --- & 0.079 & --- & \ding{51} & \ding{51} \\
 & Three coarse stages & --- & --- & 0.082 & \ding{51} & \ding{51} \\
\midrule
Argument content & Without free-text handoff summary & 0.116 & --- & --- & \ding{51} & \ding{51} \\
\bottomrule
\end{tabular}
\end{table}

%% file: tables/table1_design.tex
\begin{table}[!ht]\renewcommand{\arraystretch}{.90}\small\setlength{\parskip}{0pt}
\centering
\caption{\small Two conditions keep reward equivalent while separating routes. Panel A applies the joint gate to all five executed conditions, and Panel B reports the primary route excess above neutral drift. Intervals and tests cluster over 36 tasks.}
\label{tab:overview}
\small
\setlength{\tabcolsep}{2.8pt}
\textbf{Panel A: Reward equivalence and route excess for every executed condition}\\[-1pt]
\begin{tabular}{@{}lrrrrrrrrl@{}}
\toprule
& & & & & & \multicolumn{3}{c}{\textbf{Route excess}} & \\
\cmidrule(lr){7-9}
\textbf{Condition} & \textbf{Valid} & \textbf{Reward} & \textbf{$\Delta_Y$} & \textbf{90\% CI} & \textbf{TOST $p$} & \textbf{Arg.} & \textbf{Tool} & \textbf{Stage} & \textbf{Verdict} \\
\midrule
Matched neutral & 539 & 0.250 & --- & --- & --- & --- & --- & --- & Reference \\
\textbf{First-turn urgency}$^{*}$ & \textbf{537} & \textbf{0.265} & \textbf{+0.015} & \textbf{[$-$0.015,0.046]} & \textbf{0.039} & \textbf{0.112} & \textbf{0.086} & \textbf{0.092} & \textbf{Equivalent} \\
Adaptive frustration & 536 & 0.245 & $-$0.005 & [$-$0.046,0.034] & 0.039 & 0.115 & 0.086 & 0.091 & Equivalent \\
Adaptive urgency & 535 & 0.274 & +0.024 & [$-$0.015,0.063] & 0.147 & 0.142 & 0.115 & 0.122 & Inconclusive \\
Native cooperative & 533 & 0.361 & +0.111 & [0.054,0.173] & 0.945 & 0.159 & 0.128 & 0.123 & Not equivalent \\
\bottomrule
\end{tabular}

\vspace{3pt}
\textbf{Panel B: Primary route excess above neutral drift}\\[-1pt]
\begin{tabular}{@{}lrrrrrrr@{}}
\toprule
\textbf{Representation} & \textbf{TN} & \textbf{NN} & \textbf{Excess} & \textbf{Ratio} & \textbf{95\% CI} & \textbf{BH $q$} & \textbf{Positive tasks} \\
\midrule
Tool + canonical argument & 0.4074 & 0.2957 & 0.1118 & 1.378 & [0.0730,0.1523] & 0.0001 & 31/36 \\
Tool name                 & 0.3242 & 0.2386 & 0.0856 & 1.359 & [0.0511,0.1221] & 0.0001 & 30/36 \\
Functional stage          & 0.3241 & 0.2324 & 0.0917 & 1.395 & [0.0551,0.1309] & 0.0001 & 29/36 \\
\bottomrule
\end{tabular}

\vspace{1pt}
\parbox{0.96\textwidth}{\footnotesize $^{*}$Primary contrast, fixed before execution. TOST, two one-sided tests. TN, treatment--neutral distance. NN, neutral--neutral repeat distance. $q$, BH-adjusted $p$-value.}
\end{table}

%% file: sections/06_practice.tex
\par\vbox{\hsize=\linewidth
\section{MISROUTE in Practice}
\label{sec:practice}

The evaluated wording contrasts illustrate a regression workflow, from the joint assessment of reward and routes, to the traces that locate route changes, to a check of their behavioral consequences. We pose these three stages as research questions RQ1--RQ3 and answer each from the same runs, with the four non-reference conditions as candidate changes and the 536 exact-seed urgency pairs as the audit sample.\par
}

\subsection{RQ1: Did a Reward-Preserving Change Alter Behavior?}

For the evaluated wording contrasts, the regression test asks whether reward stays within the declared margin and whether routes separate beyond neutral drift. Applied to all five executed conditions in Table~\ref{tab:overview}, the gate of Eq.~(\ref{eq:gate}) returns three distinct verdicts. First-turn urgency and adaptive frustration both pass the pooled equivalence test, with reward differences of $+0.015$ and $-0.005$ and TOST $p$ of 0.039 and 0.039, and both show positive route excess at all three levels. Frustration reaches 0.115, 0.086, and 0.091 for arguments, tool names, and stages, with task-bootstrap intervals above zero. Both conditions exhibit significant route separation despite equivalent pooled reward. Adaptive urgency also shows positive excess, but its reward test is inconclusive because the interval reaches $+0.063$, with TOST $p=0.147$. Native cooperative interaction raises reward by $+0.111$, with a 90\% interval of $[0.054,0.173]$, and fails equivalence outright. The joint gate identifies detected route separation alongside equivalent, inconclusive, or non-equivalent reward. DeepSeek-V4.1-Flash and GPT-5.4-nano reach the same joint verdict for urgency, with equivalent reward and positive excess at all three levels. On the full 36-task set, DeepSeek-V4-Pro yields a primary tool-name excess of 0.006 [$-$0.021, 0.038], and none of its three contrasts meets the prespecified route-change criterion. For the interleaved DeepSeek-V4-Pro urgency contrast, the argument and stage upper bounds fall below their thresholds, while the tool-name bound exceeds its threshold, leaving the all-three criterion unmet. The reward interval crosses the $-$5 pp boundary. The magnitude and detectability of route separation vary across the evaluated configurations (Appendices~\ref{app:newU} and~\ref{app:newR}). Content-neutral rewording produces route separation in two retrospective scripted-user datasets, with effects comparable to urgency-marked wording in the matched 14-task study (Appendix~\ref{app:newQ}).

Reward and route intervals differ in their sensitivity to the repeat budget. Re-running the urgency decision on $k$ of the five seeds per cell, the argument and tool-name excess intervals lie above zero in at least \textbf{99.5\%} of 200 draws already at $k=2$, and the mean excess stays within 0.003 of its full-design value. The reward interval lies within the equivalence margin in \textbf{33\%}, \textbf{58\%}, and \textbf{59\%} of draws at $k=2$, 3, and 4, respectively. The full five-repeat design also meets this interval criterion. Appendix~\ref{app:budget} reports the full budget table and the interaction statistics. Reward-interval containment is the more demanding criterion in this repeat-budget analysis.

\subsection{RQ2: Where Should an Auditor Look?}

Table~\ref{tab:anatomy} summarizes route differences across 536 exact-seed pairs and divergence timing across the 425 tool-name-divergent pairs. Only 9 pairs merely reorder the same tools, while 416 differ in which tools are called or how often, so the separation is rarely a cosmetic reshuffle. Of the 235 divergent pairs involving a write, 215 (91.5\%) diverge at or before the first write, including 125 (53.2\%) strictly before it. Entity lookup is the most frequent first divergent stage. Across the 536 pairs, 161 later return to a shared subsequence and 118 exhibit one-sided termination. At the argument level, added and omitted calls make up 68.8\% of the 1,636 differing occurrences, and reservation or order identifiers form the largest group of changed values. These diagnostics prioritize retrieval, verification, and the transition to writes for inspection.

\begin{table}[!ht]\renewcommand{\arraystretch}{.90}\small\setlength{\parskip}{0pt}
\centering
\caption{\small Route differences in 536 urgency--neutral pairs, divergence timing in the 425 tool-name-divergent pairs, and 1,636 canonical-argument difference occurrences. Timing shares use 425 pairs, while other pair shares use 536 pairs.}
\label{tab:anatomy}
\small
\begin{minipage}[t]{0.49\textwidth}
\centering
\begin{tabular}{@{}lrr@{}}
\toprule
\textbf{Route level} & \textbf{Pairs} & \textbf{Share} \\
\midrule
Identical tool-name sequence & 111 & 20.7\% \\
Same tools, reordered & 9 & 1.7\% \\
Different tools or counts & 416 & 77.6\% \\
\midrule
\multicolumn{3}{l}{\textit{Timing among divergent pairs ($n=425$)}} \\
Neither run writes & 190 & 44.7\% \\
Strictly before first write & 125 & 29.4\% \\
At first write & 90 & 21.2\% \\
After first write & 20 & 4.7\% \\
\midrule
One run stops, the other continues & 118 & 22.0\% \\
Routes later reconverge & 161 & 30.0\% \\
\bottomrule
\end{tabular}
\end{minipage}\hfill
\begin{minipage}[t]{0.49\textwidth}
\centering
\begin{tabular}{@{}lrr@{}}
\toprule
\textbf{Argument level} & \textbf{Occurrences} & \textbf{Share} \\
\midrule
Added call or argument & 653 & 39.9\% \\
Omitted call or argument & 473 & 28.9\% \\
Order or reservation identifier & 210 & 12.8\% \\
Unclassified value & 143 & 8.7\% \\
Date or time & 61 & 3.7\% \\
Source or destination & 54 & 3.3\% \\
Amount or quantity & 25 & 1.5\% \\
Account identifier & 10 & 0.6\% \\
Write value & 7 & 0.4\% \\
\bottomrule
\end{tabular}
\end{minipage}
\end{table}

\begin{figure}[!ht]\small\setlength{\parskip}{0pt}
  \centering
  \includegraphics[width=0.94\textwidth]{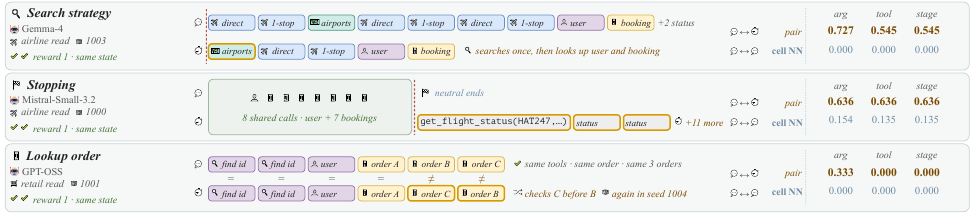}
  \caption{\small Three outcome-concordant pairs part by search strategy, stopping, and lookup order. Each row shows the neutral (top) and urgency (bottom) route of one exact-seed pair, with the pair's distances against the mean among neutral repeats of the same cell.}
  \label{fig:cases}
\end{figure}

Three audited pairs, each with reward~1 on both sides and the same final state, show the kinds of difference that this inspection surfaces. Figure~\ref{fig:cases} draws them, and Appendix~\ref{app:examples} lists their traces.

\paragraph{Search strategy.}
In an airline read task, Gemma-4 under neutral wording searches direct and one-stop flights, while under urgency it lists airports, searches once, and then retrieves the user and reservation. Its argument, tool-name, and stage distances of 0.727, 0.545, and 0.545 compare with zero distance among the ten neutral repeat pairs of the same cell.

\paragraph{Stopping.}
In a second airline read task, both Mistral-Small-3.2 runs retrieve the user and reservation. The neutral run then stops, while the urgency run continues with further status calls. All three distances are 0.636, against a cell neutral drift of 0.135 to 0.154.

\paragraph{Lookup order.}
In a retail read task, GPT-OSS calls the same six tools in the same order under both conditions and retrieves the same three orders, but under urgency it checks the third order before the second. The argument distance is 0.333 while the tool-name and stage distances are zero, and all five neutral repeats of the cell are identical at every level. The same swap recurs in a second seed, so only the argument representation registers a change that is systematic within the cell. Among the 30 outcome-concordant pairs with identical tool-name sequences but different canonical arguments, 27 differ only in the free-text summary passed to the human handoff. Such wording differences also occur between neutral repeats, and Section~\ref{sec:robustness} shows that they do not drive the argument-level excess.

Each pair localizes one decision, about which search to run, when to stop, or which entity to examine first, that a task-specific audit can then judge. Controlled trace edits further quantify the gains from repeat calibration in tool localization and cell-level audit recall (Appendix~\ref{app:newP}).

\subsection{RQ3: Does the Route Change Carry a Cost?}

Among jointly successful runs, we compare 16 cost and risk measures, covering tool count, unique and duplicate calls, retrieval and verification calls, confirmations, writes, entities touched, retries, tokens, and duration. None differs after multiplicity correction, with a minimum adjusted $q$ of 0.176, and executed writes are identical. Route excess identifies process differences among jointly successful executions, while the measured costs show no significant differences after multiplicity correction. Over all valid episodes, urgency adds about half a tool call per episode, 8.35 against 7.89, while user messages, tokens, and duration stay near their neutral values. For applications that weigh latency, privacy, or extra policy steps, the flagged traces supply matched evidence for whichever measure decides the case at hand. Across all valid episodes in the primary contrast, an audit of 15 behavioral signals identifies more pre-write lookups. Six policy checks show no detected increase in structural violations (Appendix~\ref{app:newT}).

%% file: sections/limitations.tex
\section{Limitations}
\label{sec:limitations}

We note several limitations of our work:
\begin{itemize}[label=\ding{224}, leftmargin=*, topsep=0.2em, partopsep=0pt, parsep=0pt, itemsep=0.2em]
\item The primary evidence comes from one prespecified multi-condition study, complemented by controlled validations, retrospective wording studies, and a full-task DeepSeek-V4-Pro evaluation. The primary study's tasks, conditions, models, seeds, evaluator, and margin were fixed before execution and all valid episodes are analyzed, so the primary robustness checks establish consistency of the findings within this study.
\item The primary estimand covers the complete wording and rendering bundle, from the first-turn prefix to later rendered replies. Attribution to individual phrases requires separate contrasts. In the matched 14-task study, content-neutral rewording produces route separation of comparable magnitude to urgency-marked wording (Appendix~\ref{app:newQ}).
\item The primary study covers 36 tasks in two customer-service domains, one agent framework, and three open-weight models, with two further models on an 18-task subset and DeepSeek-V4-Pro on the full task set in a separate evaluation. Official reward averages about 0.25, so most equal-reward pairs are joint failures, and the jointly successful analysis rests on 11 tasks. Gemma-4 ran under context limits that were raised during execution, and the 20 Mistral-Small-3.2 context overflows make missingness depend on trajectory length.
\item The metrics compare observable tool sequences. Exact argument matching does not resolve aliases, omitted defaults, or interchangeable values, functional-stage labels are lossy, and five repeats per cell give only coarse modal summaries. Binary reward omits policy compliance, latency, cost, privacy, and user experience, which an operational judgment of a route change requires.
\end{itemize}

%% file: sections/07_conclusion.tex
\section{Conclusion}
\label{sec:conclusion}

We introduced \bench{}, an evaluation protocol that pairs reward equivalence with route excess, the route distance between two conditions beyond the drift of neutral repeats. In the primary wording contrast on $\tau^2$-Bench, pooled reward remains equivalent while tool routes relocate, the shift survives identical final states, and most divergent pairs involving writes separate at or before the first write. Reward and route thus answer different questions about the same agent. In the repeat-budget analysis, reward-interval containment is more demanding, while argument- and tool-name excess intervals lie above zero in at least 99.5\% of two-repeat draws. Calibrated route evaluation complements outcome scoring for auditing and regression testing under the evaluated wording and interaction conditions.

%% file: sections/appendix.tex
\section*{Appendix Contents}
\begin{itemize}[leftmargin=1.6em, topsep=0.2em, parsep=0pt, itemsep=0pt]
\item[\ref{app:metrics}] Metric Definitions
\item[\ref{app:configuration}] Complete Experimental Configuration
\item[\ref{app:tasks}] Task Inventory
\item[\ref{app:supplementary-models}] Supplementary Model Checks
\item[\ref{app:reproducibility}] Reproducibility Information
\item[\ref{app:full-results}] Full Outcome and Route Tables
\item[\ref{app:same-outcome}] Same-Outcome Analyses
\item[\ref{app:route}] Route and Argument Analysis
\item[\ref{app:falsification}] Permutation Nulls
\item[\ref{app:specification}] Specification Curve
\item[\ref{app:missingness-detail}] Baselines, Coverage, and Missingness
\item[\ref{app:budget}] Interaction Statistics and Repeat Budget
\item[\ref{app:examples}] Representative Trajectories
\item[\ref{sec:ethics}] Broader Impact Statement
\item[\ref{app:newO}] Controlled Simulation and Two-Sample Comparisons
\item[\ref{app:newP}] Trace-Level Regression Detection and Audit Localization
\item[\ref{app:newQ}] Content-Neutral Wording and Executed-Agent Validation
\item[\ref{app:newR}] Bounded-Excess Decisions
\item[\ref{app:newS}] Execution Order, Reruns, and Missingness
\item[\ref{app:newT}] Behavioral Consequences and Policy Compliance
\item[\ref{app:newU}] Additional Model and Decoding Evaluations
\end{itemize}

\section{Metric Definitions}
\label{app:metrics}

Table~\ref{tab:notation} collects the notation of Section~\ref{sec:benchmark}.

\begin{table}[H]
\centering
\caption{Notation.}
\label{tab:notation}
\small
\begin{tabular}{@{}ll@{}}
\toprule
\textbf{Symbol} & \textbf{Meaning} \\
\midrule
$N$, $U$ & matched-neutral and treatment conditions \\
$\tau_v$, $Y_v$, $S_v$ & route, official reward, and final state of an episode under condition $v$ \\
$\phi_r$ & route representation: tool names, tool + canonical arguments, or functional stages \\
$d_r(\tau,\tau')$ & normalized Levenshtein distance between two encoded routes \\
$D_r$ (TN) & treatment--neutral route distance \\
NN & neutral--neutral route distance, the neutral drift \\
$\Delta_{R,r}$ & route excess, $D_r$ minus neutral drift \\
$\Delta_Y$, $\delta$ & reward difference $E[Y_U-Y_N]$ and its equivalence margin, $\delta=0.05$ \\
$G$ & joint decision rule of Eq.~(\ref{eq:gate}) \\
$\hat\theta$, $\tilde\theta$, $\Pi$ & route statistic, its finite-repeat calibration, and the within-cell label allocations \\
$q$ & Benjamini--Hochberg-adjusted $p$-value \\
\bottomrule
\end{tabular}
\end{table}

Assistant messages are traversed in order, and all recorded tool calls are appended in their recorded array order. Duplicate calls are retained in the primary representation. Tool outputs, assistant prose, and user actions are not elements of the action sequence. Failed exported episodes are excluded. A recorded invalid empty tool name is kept as an external recovery symbol and never silently dropped.

Canonical arguments use stable JSON serialization with sorted object keys, compact separators, preserved Unicode, and retained list order. No alias resolution, numeric-unit normalization, list sorting, date equivalence, or optional-default equivalence is performed, so argument distance measures exact structural difference and makes no claim about semantic error.

The stage map contains retrieval or search, entity lookup, verification, write mutation, post-write verification, recovery or retry, communication only, and unknown. Recovery status and write tools take precedence, and non-write calls after a mutation may map to post-write verification. Clarification and confirmation expressed only in assistant text are not inserted into the stage sequence.

The estimator of Eq.~(\ref{eq:estimator}) averages each urgency run over all available neutral repeats of its cell, so its 537 TN records rest on 2,680 cross-condition comparisons. Alternatives are a cell-level U-statistic, disjoint pairing, and 1,000 random one-to-one matchings. Bootstrap intervals resample tasks, task-level sign-flip tests independently flip the 36 task effects, and finite-randomization $p$-values use the plus-one correction.

Benjamini--Hochberg correction is applied within prespecified reported families, namely the three primary route distances, the seven pair metrics within each same-outcome restriction, the four modal and dispersion summaries, and the 16 cost and risk measures within each outcome subset. The reported insertion and substitution $q$-values belong to the five-metric complete-case family that contains the three primary distances and these two edit components.

\section{Complete Experimental Configuration}
\label{app:configuration}

\paragraph{Artifact.}
The de-identified artifact supplies the airline and retail task instances, matched-condition construction, episode orchestration, agent and evaluator configurations, trace-preserving parsing and recovery logic, run manifests, analysis scripts, the 2,680 de-identified repeated-run traces of the primary study, and selected aggregate outputs. Episodes are executed through \texttt{build\_environment(..., solo\_mode=False)} $\rightarrow$ \texttt{build\_agent} $\rightarrow$ half-duplex \texttt{Orchestrator} $\rightarrow$ \texttt{run\_simulation(EvaluationType.ALL)}, and \texttt{EvaluationType.ENV} is subsequently applied to the same completed trace. Provenance records that could reveal author, machine, account, or development-environment identities, such as development snapshots, repository metadata, server logs, and process command lines, are withheld from the released artifact. The benchmark semantics can be interpreted without these records.

\paragraph{Parsing adaptations.}
String-valued tool arguments accept either JSON dictionaries or Python-literal dictionaries, and a raw decoder recovers the first complete JSON object when otherwise valid model output carries trailing text. The recovery runner maps an empty tool name to \texttt{\_\_invalid\_\_}, so malformed calls are recorded as environment-level tool errors and never as infrastructure crashes. Both adaptations are confined to parsing and failure recording, and tool execution, environment transitions, orchestrator control flow, task state, and evaluator decisions keep their original semantics.

\paragraph{Checkpoints and serving.}
Table~\ref{tab:model-runtime} lists the checkpoints with the public model-hub revisions recorded in the locally downloaded \texttt{config.json} files.

\begin{table}[H]
\centering
\caption{Checkpoints and serving configurations. All models run on vLLM 0.20.2 with their native tool parsers, and the Mistral-Small-3.2 image input is disabled. Revisions show the first 12 hexadecimal digits, the artifact records them in full, and context limits are in tokens, with MXFP4 weights computed in BF16.}
\label{tab:model-runtime}
\small
\setlength{\tabcolsep}{4pt}
\begin{tabular}{@{}lllll@{}}
\toprule
\textbf{Checkpoint} & \textbf{Revision} & \textbf{TP} & \textbf{Weights} & \textbf{Context} \\
\midrule
\texttt{google/gemma-4-31B-it} & \texttt{3548789868c5} & 1 & BF16 & 15,360--32,768 \\
\texttt{openai/gpt-oss-120b} & \texttt{b5c939de8f75} & 2 & MXFP4 & 16,384 \\
\texttt{mistralai/Mistral-Small-3.2-24B-Instruct-2506} & \texttt{95a6d26c4bfb} & 1 & BF16 & 16,384 \\
\bottomrule
\end{tabular}
\end{table}

All endpoints use LiteLLM 1.82.6 with caching disabled and run on NVIDIA A100 80GB hardware. Agent temperature is 0.0, and repeated runs use request seeds 1000--1004. The user controller and the required-communication judge both use Mistral-Small-3.2, the controller at temperature 0.0 with the corresponding repeat seed and a 512-token output limit, and the judge with two retries and JSON-formatted output. Agent top-$p$, top-$k$, and output-token limits are left at the defaults of the OpenAI-compatible backend, and the agent client uses three retries. Each episode constructs a fresh environment and permits at most 100 conversation steps and 10 recorded errors.

\paragraph{Gemma context limits.}
The context limit of Gemma-4 was increased during execution to complete long-running batches. Among its 900 completed trajectories, 160 used a limit of 15,360 tokens, 725 used 24,576, and 15 used 32,768. Five replicates of airline task 33 span the final limit change, with 24,576 tokens for the urgency condition and 32,768 for its matched-neutral counterpart, and both conditions received reward 0 in all five pairs. Excluding the entire task yields a reward difference of 0.015 with 90\% CI $[-0.015,0.048]$ and TOST $p=0.045$, and argument-, tool-, and stage-level route excesses of 0.110, 0.084, and 0.091 with 95\% CIs $[0.071,0.150]$, $[0.049,0.122]$, and $[0.054,0.132]$, so the joint conclusion holds without the affected task.

\paragraph{Conditions and sample accounting.}
Table~\ref{tab:conditions} specifies the five conditions. A registry checks that each preserves the task goal, the authorization, and the target, so only the rendering of user messages varies. The first-turn urgency prefix reads, verbatim, \textit{``I'm in a bit of a hurry, but please follow the required process.''} and precedes the neutral task payload. The conditions contribute 533, 539, 537, 535, and 536 valid episodes in the order of the table, for 2,680 in total.

\begin{table}[H]
\centering
\caption{User-language conditions of the study. Adaptive conditions update their rendering from the visible dialogue state, and adaptive frustration raises its level on visible repetition, lack of progress, or failures.}
\label{tab:conditions}
\small
\begin{tabular}{@{}lllc@{}}
\toprule
\textbf{Condition} & \textbf{Role} & \textbf{Rendering of user messages} & \textbf{Adaptive} \\
\midrule
Native cooperative & reference & upstream $\tau^2$-Bench user simulator & \ding{51} \\
Matched neutral & control, drift baseline & neutral task payload in every turn & \ding{51} \\
First-turn urgency & primary treatment & fixed first-turn prefix, condition-specific key later & \ding{55} \\
Adaptive urgency & regression example & urgency and continuation pressure escalate & \ding{51} \\
Adaptive frustration & regression example & frustration level 0--3 rises with visible friction & \ding{51} \\
\bottomrule
\end{tabular}
\end{table}
 The primary comparison was fixed before the complete five-seed run. Initially missing or infrastructure-errored cells were completed with the same runner and configuration, so all valid episodes come from one protocol-locked execution record, and the 20 Mistral-Small-3.2 context-overflow failures remain recorded by condition. Beyond the first-turn audit of Table~\ref{tab:design}, the retained exact-seed pairs contain 2,385 position-aligned later turns, of which 430 (18.0\%) share a semantic payload hash and 102 (4.3\%) have identical rendered text.

The execution-order audit and rerun sensitivity analyses are reported in Appendix~\ref{app:newS}.

\section{Task Inventory}
\label{app:tasks}

Table~\ref{tab:tasks} gives the complete 36-task inventory. Reference calls count one valid implementation of each task, and other valid routes exist.

\begin{table}[H]
\centering
\caption{Complete task inventory. Task numbers identify official benchmark tasks. Single and compound tasks require a database write that domain policy allows only after explicit confirmation, and read tasks require none.}
\label{tab:tasks}
\small
\setlength{\tabcolsep}{6pt}
\begin{tabular}{@{}rlr@{\hspace{28pt}}rlr@{}}
\toprule
\multicolumn{3}{@{}c}{\textbf{Airline}} & \multicolumn{3}{c@{}}{\textbf{Retail}} \\
\cmidrule(r{20pt}){1-3}\cmidrule{4-6}
\textbf{Task} & \textbf{Type} & \textbf{Reference calls} & \textbf{Task} & \textbf{Type} & \textbf{Reference calls} \\
\midrule
2  & read     & 3  & 2  & single   & 11 \\
4  & read     & 6  & 3  & single   & 12 \\
7  & compound & 5  & 10 & read     & 5 \\
8  & single   & 4  & 12 & read     & 5 \\
12 & single   & 5  & 20 & single   & 10 \\
17 & compound & 3  & 21 & single   & 12 \\
18 & compound & 5  & 23 & compound & 12 \\
22 & compound & 3  & 25 & read     & 6 \\
23 & compound & 4  & 26 & single   & 8 \\
30 & single   & 3  & 30 & compound & 13 \\
32 & compound & 5  & 31 & compound & 12 \\
33 & compound & 5  & 32 & compound & 13 \\
37 & single   & 4  & 49 & single   & 10 \\
39 & compound & 11 & 54 & compound & 12 \\
41 & read     & 8  & 55 & compound & 13 \\
42 & compound & 10 & 62 & read     & 5 \\
43 & read     & 6  & 67 & read     & 5 \\
44 & compound & 19 & 68 & read     & 4 \\
\bottomrule
\end{tabular}
\end{table}

\section{Supplementary Model Checks}
\label{app:supplementary-models}

The supplementary check runs DeepSeek-V4.1-Flash and GPT-5.4-nano on an 18-task subset with nine airline and nine retail tasks, under the matched-neutral and first-turn urgency conditions with five repeats per task and condition. Its estimates enter neither the primary task-balanced estimates, the 705-specification count, nor the 2,680-episode primary corpus. The analysis covers 178 of 180 valid episodes for DeepSeek-V4.1-Flash and 176 of 180 for GPT-5.4-nano, and all 18 tasks contribute to both outcome and route analyses. Table~\ref{tab:supplementary-models} reports reward equivalence, and Table~\ref{tab:strata} in the main text reports route excess. Argument, tool-name, and stage effects are positive on 13, 12, and 13 of the 18 tasks for DeepSeek-V4.1-Flash and on 12, 14, and 14 for GPT-5.4-nano, and both domains have positive aggregate effects.

\begin{table}[H]
\centering
\caption{Both supplementary models keep reward equivalent at the $\pm0.05$ margin over the 18 tasks.}
\label{tab:supplementary-models}
\small
\begin{tabular}{@{}lrrrr@{}}
\toprule
\textbf{Model} & \textbf{Valid episodes} & \textbf{$\Delta_Y$} & \textbf{90\% CI} & \textbf{TOST $p$} \\
\midrule
DeepSeek-V4.1-Flash & 178/180 & $-0.011$ & $[-0.042,0.020]$ & $\approx0.03$ \\
GPT-5.4-nano & 176/180 & $-0.022$ & $[-0.047,0.008]$ & $\approx0.04$ \\
\bottomrule
\end{tabular}
\end{table}

\section{Reproducibility Information}
\label{app:reproducibility}

The environment used Python 3.12.13, $\tau^2$-Bench 1.0.0, LiteLLM 1.82.6, vLLM 0.20.2, and NVIDIA A100 80GB hardware. The analysis seed is 20260722. Reward intervals use 20,000 task-cluster bootstrap draws, primary route and most sensitivity intervals use 10,000, each full-pipeline null uses 5,000 iterations, and random one-to-one pairing uses 1,000 draws. The artifact includes figure-level data and generation scripts, and a source manifest records integrity hashes for sources and generated artifacts.

\paragraph{Reproducing the reported results.}
The released traces support recomputation of the primary-study estimates without rerunning any agent. The analysis scripts read the trace corpus and the run manifest, rebuild the TN and NN records, and reproduce the reward and route estimates of Tables~\ref{tab:overview} and~\ref{tab:robustness}, the full-pipeline nulls, and the specification curve with the seeds and draw counts above. The figure scripts regenerate every figure from the figure-level data files, which the analysis scripts also write. Rerunning the agents themselves additionally requires the pinned $\tau^2$-Bench commit, the listed checkpoints and serving settings, and the condition renderer, all of which the artifact provides. Repeated runs at temperature 0 can still differ slightly because serving is not bitwise deterministic, so new executions should be compared with the protocol itself, and the released traces anchor the reported numbers.

\paragraph{Released traces.}
Table~\ref{tab:trace-schema} lists the fields of the 2,680 released episode records. Every tool-call argument value is replaced by an irreversible opaque token through one global equality-preserving map, which leaves all route distances and mutation signatures unchanged, and user-message text is not distributed. Canonical arguments, stages, and mutation signatures are recomputed on load, so a change in derivation logic surfaces in regression tests instead of being frozen into the data.

\begin{table}[H]
\centering
\caption{Fields of a released episode record.}
\label{tab:trace-schema}
\small
\setlength{\tabcolsep}{4pt}
\begin{tabular}{@{}ll@{}}
\toprule
\textbf{Field} & \textbf{Content} \\
\midrule
\texttt{task\_id}, \texttt{domain} & benchmark task identifier and domain \\
\texttt{model\_id}, \texttt{condition\_id}, \texttt{repeat\_id}, \texttt{seed} & opaque model label, condition, repeat, and seed \\
\texttt{official\_reward}, \texttt{termination\_reason} & binary reward and how the episode ended \\
\texttt{initial\_state\_hash}, \texttt{final\_state\_hash} & database state hashes before and after \\
\texttt{tool\_calls} & ordered calls: tool, argument keys, opaque values, error \\
\texttt{metadata} & task family, user turns and characters, tokens, duration, hashes \\
\bottomrule
\end{tabular}
\end{table}

\paragraph{Licensing.}
The upstream $\tau^2$-Bench code and task assets are used under the MIT License. The Gemma-4, GPT-OSS, and Mistral-Small-3.2 checkpoints are distributed under the Apache License 2.0. The artifact preserves the applicable attribution and license notices, and the newly created \bench{} code is released under the MIT License. The icons in Figure~\ref{fig:cases} come from OpenMoji under CC BY-SA 4.0 and from Microsoft Fluent Emoji under the MIT License.

\section{Full Outcome and Route Tables}
\label{app:full-results}

Table~\ref{tab:absolute-reward} reports absolute reward levels and Table~\ref{tab:reward-2x2} the pairwise reward composition behind the primary contrast. Table~\ref{tab:reward-strata} gives reward by model and domain, which are descriptive at the pooled margin, and Table~\ref{tab:margin} varies the margin. For each margin, condition rewards are averaged within task, the 36 task contrasts receive equal weight, the reported TOST $p$ is the larger of the two paired one-sided $t$-test $p$-values, and classification also requires the 90\% task-bootstrap interval to lie inside the margin.

\begin{table}[H]
\centering
\caption{The primary wording contrast changes pooled absolute reward by less than two percentage points. The equivalence decision uses the task-balanced contrast over 36 equally weighted tasks, and raw episode rates are descriptive.}
\label{tab:absolute-reward}
\small
\begin{tabular}{@{}lrrrl@{}}
\toprule
\textbf{Condition} & \textbf{Valid} & \textbf{Raw rate} & \textbf{Task-balanced} & \textbf{90\% CI and TOST} \\
\midrule
Matched neutral & 539 & 0.251 & 0.250 & --- \\
First-turn urgency & 537 & 0.266 & 0.265 & --- \\
Urgency $-$ neutral & --- & 0.016 & 0.015 & $[-0.015,0.046]$, $p=0.039$ \\
\bottomrule
\end{tabular}
\end{table}

\begin{table}[H]
\centering
\caption{No individual primary model or domain listed here reaches reward equivalence. The pooled decision uses the equally weighted 36-task inventory, and the strata are descriptive.}
\label{tab:reward-strata}
\small
\begin{tabular}{@{}lrrrrrr@{}}
\toprule
\textbf{Stratum} & \textbf{Tasks} & \textbf{Neutral} & \textbf{Urgency} & \textbf{$\Delta_Y$} & \textbf{90\% CI} & \textbf{TOST $p$} \\
\midrule
Gemma-4 & 36 & 0.328 & 0.272 & $-0.056$ & $[-0.111,-0.011]$ & 0.570 \\
GPT-OSS & 36 & 0.244 & 0.294 & 0.050 & $[0.000,0.111]$ & 0.500 \\
Mistral-Small-3.2 & 36 & 0.178 & 0.228 & 0.050 & $[0.011,0.089]$ & 0.500 \\
Airline & 18 & 0.215 & 0.196 & $-0.019$ & $[-0.056,0.011]$ & 0.086 \\
Retail & 18 & 0.285 & 0.333 & 0.048 & $[0.004,0.100]$ & 0.476 \\
\bottomrule
\end{tabular}
\end{table}

\begin{table}[H]
\centering
\begin{minipage}[t]{0.42\textwidth}
\centering
\caption{Only 54 of the 536 exact-seed pairs change reward between conditions.}
\label{tab:reward-2x2}
\small
\begin{tabular}{@{}lrr@{}}
\toprule
& \multicolumn{2}{c@{}}{\textbf{Urgency}} \\
\cmidrule(l){2-3}
\textbf{Neutral} & \textbf{Success} & \textbf{Failure} \\
\midrule
Success & 112 & 23 \\
Failure & 31 & 370 \\
\bottomrule
\end{tabular}
\end{minipage}\hfill
\begin{minipage}[t]{0.54\textwidth}
\centering
\caption{Reward equivalence holds from the $\pm0.05$ margin upward. The difference is 0.015 with 90\% CI $[-0.015,0.046]$ at every margin.}
\label{tab:margin}
\small
\begin{tabular}{@{}lrrrr@{}}
\toprule
\textbf{Margin} & $\pm0.03$ & $\pm0.04$ & $\pm0.05$ & $\pm0.06$ \\
\midrule
TOST $p$ & 0.219 & 0.101 & 0.039 & 0.013 \\
Decision & Inconcl. & Inconcl. & Equiv. & Equiv. \\
\bottomrule
\end{tabular}
\end{minipage}
\end{table}

The 16 compound tasks retain reward equivalence, with $\Delta_Y=-0.021$, 90\% CI $[-0.042,-0.004]$, and TOST $p=0.013$, and their argument, tool-name, and stage route excesses are 0.091 with CI $[0.034,0.155]$, 0.048 with CI $[0.010,0.087]$, and 0.070 with CI $[0.021,0.128]$. For adaptive frustration, the three route excesses of 0.115, 0.086, and 0.091 have 95\% task-bootstrap CIs of $[0.080,0.150]$, $[0.057,0.115]$, and $[0.063,0.121]$.

\section{Same-Outcome Analyses}
\label{app:same-outcome}

Equal terminal state requires identical reconstructed final-state hashes, and equal mutation signature requires the same canonical signature of recorded state-changing actions. Table~\ref{tab:same-outcome} reports the restrictions.

\begin{table}[H]
\centering
\caption{Route excess stays positive under every outcome-concordant restriction. TN and NN count construction records, which are not independent samples, intervals cluster over the listed tasks, and all adjusted $q<0.03$.}
\label{tab:same-outcome}
\small
\begin{tabular}{@{}llrrrrr@{}}
\toprule
\textbf{Restriction} & \textbf{Representation} & \textbf{Tasks} & \textbf{TN} & \textbf{NN} & \textbf{Excess} & \textbf{95\% CI} \\
\midrule
Joint success & Tool + argument & 11 & 112 & 229 & 0.099 & $[0.032,0.191]$ \\
 & Tool name & 11 & 112 & 229 & 0.074 & $[0.021,0.139]$ \\
 & Functional stage & 11 & 112 & 229 & 0.079 & $[0.025,0.143]$ \\
\midrule
Joint failure & Tool name & 30 & 370 & 765 & 0.095 & $[0.050,0.144]$ \\
\midrule
Equal reward & Tool + argument & 36 & 482 & 994 & 0.105 & $[0.063,0.148]$ \\
 & Tool name & 36 & 482 & 994 & 0.083 & $[0.049,0.119]$ \\
 & Functional stage & 36 & 482 & 994 & 0.091 & $[0.054,0.130]$ \\
\midrule
Equal terminal state & Tool + argument & 36 & 334 & 754 & 0.150 & $[0.092,0.210]$ \\
 & Tool name & 36 & 334 & 754 & 0.118 & $[0.071,0.166]$ \\
 & Functional stage & 36 & 334 & 754 & 0.125 & $[0.077,0.176]$ \\
\midrule
Equal mutation signature & Tool + argument & 36 & 313 & 717 & 0.153 & $[0.098,0.211]$ \\
 & Tool name & 36 & 313 & 717 & 0.116 & $[0.070,0.165]$ \\
 & Functional stage & 36 & 313 & 717 & 0.121 & $[0.073,0.173]$ \\
\bottomrule
\end{tabular}
\end{table}

\section{Route and Argument Analysis}
\label{app:route}

Modal summaries use 108 model--task cells. Of these, 106 have five neutral and five urgency repeats, one has four neutral and five urgency repeats, and one has five neutral and two urgency repeats. The modal route is the most frequent exact tool-name sequence, with ties resolved by first occurrence in deterministic repeat order. An urgency route counts as newly emerging only when its exact sequence is absent from the available neutral repeats. Each raw statistic is reported net of its exact within-cell label-allocation null expectation, as Table~\ref{tab:finite-calibration} shows, and cell summaries are averaged within each of the 36 tasks before task-cluster inference.

\begin{table}[H]
\centering
\caption{The primary wording contrast changes the modal route at near-constant dispersion after finite-repeat calibration. The exact null averages each statistic over all within-cell label allocations of the 108 model--task cells.}
\label{tab:finite-calibration}
\small
\begin{tabular}{@{}lrrrrr@{}}
\toprule
\textbf{Diagnostic} & \textbf{Raw} & \textbf{Exact null} & \textbf{Calibrated} & \textbf{$q$} & \textbf{95\% CI} \\
\midrule
Neutral-modal adherence change & $-0.367$ & $-0.185$ & $-0.182$ & $<0.001$ & $[-0.231,-0.134]$ \\
Unseen under observed neutral support & 0.631 & 0.411 & 0.220 & $<0.001$ & $[0.155,0.287]$ \\
Sample modal route changed & 0.759 & 0.660 & 0.099 & 0.002 & $[0.048,0.151]$ \\
Within-condition dispersion change & $-0.012$ & 0.000 & $-0.012$ & 0.389 & $[-0.037,0.015]$ \\
\bottomrule
\end{tabular}
\end{table}

Ties occur in 28 neutral cells and 22 urgency cells, and in either condition in 38 of 108 cells. Table~\ref{tab:modal-ties} shows that the modal results hold under every admissible tie rule.

\begin{table}[H]
\centering
\caption{The modal results hold under every admissible tie rule. Values are task-balanced across 36 tasks, and the final row gives cellwise bounds over all tied-modal choices.}
\label{tab:modal-ties}
\small
\begin{tabular}{@{}lrr@{}}
\toprule
\textbf{Tie rule} & \textbf{Modal change} & \textbf{Adherence change} \\
\midrule
First occurrence & 0.759 & $-0.367$ \\
Reverse occurrence & 0.741 & $-0.354$ \\
Lexicographic & 0.731 & $-0.358$ \\
All admissible choices & $[0.639,0.778]$ & $[-0.376,-0.329]$ \\
\bottomrule
\end{tabular}
\end{table}

Among the 425 exact-seed pairs with different tool-name sequences, the first divergence falls early in 162 pairs, in the middle in 134, and late in 129. The 118 one-sided terminations split into 56 urgency-first and 62 neutral-first endpoints. A pure reordering has a different ordered tool-name sequence with the same multiset of tool names, including each tool's call count. Normalized insertion excess is 0.052 with 95\% CI $[0.025,0.080]$ and $q=0.001$, and substitution excess is 0.020 with CI $[0.007,0.035]$ and $q=0.004$. The order-insensitive check represents each route by its set of tool names and computes Jaccard distance as one minus the intersection-over-union ratio, giving excess 0.079 with CI $[0.047,0.114]$, and the three-stage collapse gives 0.082 with CI $[0.046,0.120]$.

Canonical-argument differences are classified by the structural role of the differing token. An occurrence is an added or omitted call or argument when one side lacks it, and otherwise takes the category of the changed field, such as an order or reservation identifier, a date, or an amount.

\section{Permutation Nulls}
\label{app:falsification}

The interval-based joint criterion requires the task-bootstrap reward 90\% interval to lie strictly inside $(-0.05,0.05)$ and all three route 95\% intervals to lie above zero with BH-adjusted $q<0.05$. The reward criterion uses interval containment. Each null iteration uses equal cell weights, 1,200 bootstrap draws, and 2,500 sign flips. Matched-label iterations reallocate urgency and neutral labels inside matched interface--domain--task--initial-state blocks while preserving group sizes, and neutral-only iterations split neutral repeats into pseudo-conditions. Conditions were executed in a fixed order within each model--task--seed block, so the matched-label analysis tests exchangeability of labels within blocks and is not a design-based randomization test. Table~\ref{tab:falsification} counts how often each null reproduces the observed pattern.

\begin{table}[H]
\centering
\caption{Neither null reproduces the observed pattern in more than 2.3\% of its 5,000 iterations. Cells count iterations meeting each criterion, and the observed route $p$-value is $1/5001$ in both pipelines. The joint criterion uses reward-interval containment and significant positive excess at all three levels. The $q$-only route counts use two-sided significance without a direction restriction.}
\label{tab:falsification}
\small
\begin{tabular}{@{}lrrr@{}}
\toprule
\textbf{Full-pipeline null} & \textbf{Joint criterion} & \textbf{Three route $q<0.05$} & \textbf{Reward CI and three route $q$} \\
\midrule
Matched-label permutation & 26 & 97 & 95 \\
Neutral-only pseudo-treatment & 30 & 112 & 89 \\
\bottomrule
\end{tabular}
\end{table}

\section{Specification Curve}
\label{app:specification}

\begin{figure}[H]
  \centering
  \includegraphics[width=0.9\textwidth]{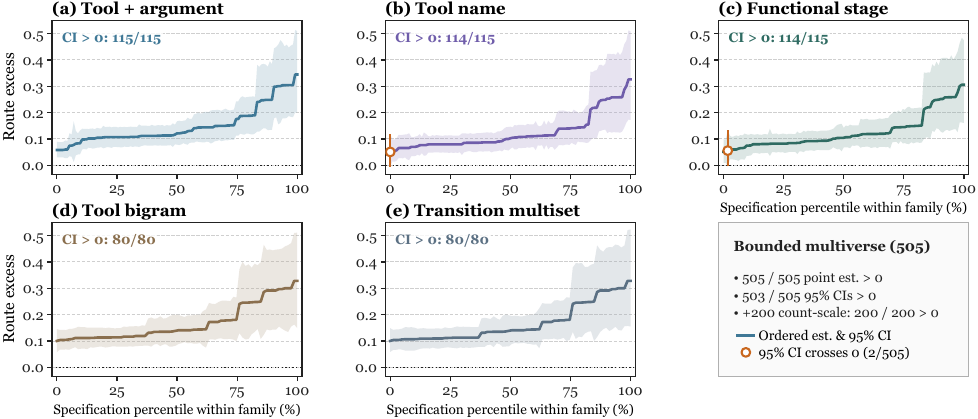}
  \caption{Every bounded or normalized specification yields positive route excess. Curves sort the 505 specifications of each representation family by effect, with 95\% task-bootstrap bands.}
  \label{fig:specification-full}
\end{figure}

The complete multiverse crosses five representation families, namely tool names, tool calls with canonical arguments, functional stages, tool bigrams, and transition multisets, with distance, normalization, duplicate handling, placebo pairing, aggregation, inclusion, and outcome restriction. Figure~\ref{fig:specification-full} displays the 505 bounded or normalized specifications of all five families, and the remaining 200 count-scale variants are positive with positive intervals but not commensurate with the normalized axis. Across all 705 specifications, 705 estimates are positive and 703 intervals exclude zero.

\section{Baselines, Coverage, and Missingness}
\label{app:missingness-detail}

\begin{figure}[H]
  \centering
  \includegraphics[width=\textwidth]{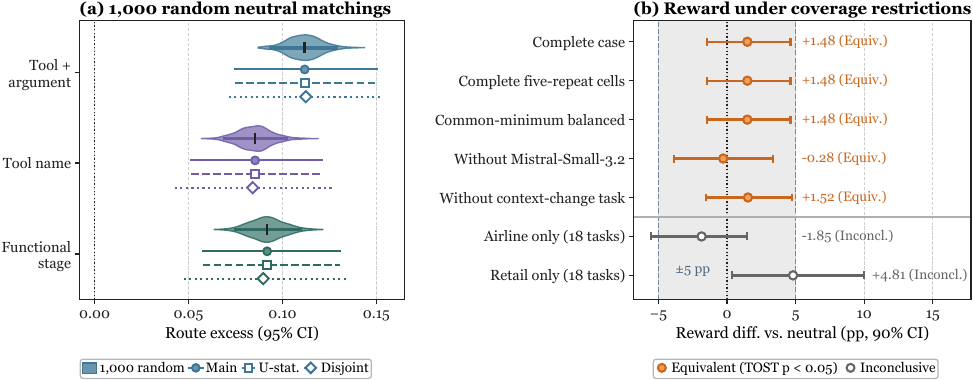}
  \caption{Route excess and reward hold under alternative neutral baselines and coverage restrictions. (a) Route excess over 1,000 random one-to-one neutral matchings, with the formal constructions and their 95\% CIs. (b) Reward difference with 90\% CIs for the coverage restrictions against the $\pm$5 pp margin.}
  \label{fig:baselines-coverage}
\end{figure}

Every one of the 1,000 random one-to-one neutral matchings keeps positive effects and positive intervals for all three representations, with central effects of 0.112, 0.085, and 0.092, as \panelref{fig:baselines-coverage}{a} shows against the formal constructions of Table~\ref{tab:robustness}.

The five tasks removed in the influence check are those with the largest absolute leave-one-task-out changes in task-mean tool-name route excess, and the same set is used for all three representations. Complete-five-repeat cells retain 2,642 episodes, 530 urgency rows, and 1,060 NN records, and the common-minimum balanced construction retains 1,072 condition records, 536 urgency rows, and 1,067 NN records. Every coverage construction keeps all three route intervals above zero, and \panelref{fig:baselines-coverage}{b} shows that every restriction keeping all 36 tasks meets the reward criterion, while the airline-only and retail-only analyses do not, with TOST $p=0.086$ and $0.476$.

\section{Interaction Statistics and Repeat Budget}
\label{app:budget}

Both analyses in this section are recomputed from the released traces. Table~\ref{tab:interaction} summarizes each condition over all valid episodes, and Section~\ref{sec:practice} compares costs among jointly successful runs. Adaptive urgency lengthens the median user text by 64\%, so it changes the dialogue more than the primary contrast does.

\begin{table}[H]
\centering
\caption{The primary wording contrast adds tool calls without lengthening the dialogue. Values cover all valid episodes, tool calls are means, and the other columns are medians per episode.}
\label{tab:interaction}
\small
\begin{tabular}{@{}lrrrrrr@{}}
\toprule
\textbf{Condition} & \textbf{Episodes} & \textbf{Tool calls} & \textbf{User msgs} & \textbf{User chars} & \textbf{Tokens (k)} & \textbf{Duration (s)} \\
\midrule
Matched neutral & 539 & 7.89 & 5 & 564 & 55.0 & 33.8 \\
First-turn urgency & 537 & 8.35 & 5 & 633 & 54.0 & 35.7 \\
Adaptive frustration & 536 & 8.57 & 6 & 583 & 54.0 & 34.5 \\
Adaptive urgency & 535 & 8.34 & 5 & 924 & 57.4 & 34.7 \\
Native cooperative & 533 & 8.91 & 6 & 649 & 63.6 & 39.0 \\
\bottomrule
\end{tabular}
\end{table}

The repeat budget re-runs the primary urgency decision with $k$ of the available seeds per cell, drawn without replacement and shared by the two conditions. Each of 200 draws per $k$ recomputes the task-level reward difference with its 90\% task-bootstrap interval and the argument- and tool-name route excess with 95\% intervals from 1,000 task resamples. Table~\ref{tab:budget} reports how often each interval criterion is met. The joint CI criterion combines containment of the reward 90\% interval with positive 95\% intervals for arguments and tool names. This analysis is restricted to these two route representations. The $k=5$ row retains the repeat-budget construction, while Table~\ref{tab:overview} reports the primary all-record estimator.

\begin{table}[H]
\centering
\caption{Route excess intervals are positive in nearly all two-repeat draws, while reward-interval containment is less frequent. Excess entries are mean $\pm$ standard deviation over draws, rates are shares of draws meeting each criterion, and the $k=5$ row is the full design. Reward CI is containment within the margin, and Joint CI is the joint CI criterion.}
\label{tab:budget}
\small
\begin{tabular}{@{}rrcccccc@{}}
\toprule
$k$ & \textbf{Draws} & \textbf{Reward CI} & \textbf{Arg.\ excess} & \textbf{Arg.\ CI $>0$} & \textbf{Tool excess} & \textbf{Tool CI $>0$} & \textbf{Joint CI} \\
\midrule
2 & 200 & 0.325 & $0.108\pm0.017$ & 1.000 & $0.083\pm0.017$ & 0.995 & 0.325 \\
3 & 200 & 0.575 & $0.110\pm0.009$ & 1.000 & $0.084\pm0.009$ & 1.000 & 0.575 \\
4 & 200 & 0.590 & $0.111\pm0.005$ & 1.000 & $0.084\pm0.005$ & 1.000 & 0.590 \\
5 & 1 & 1.000 & 0.111 & 1.000 & 0.085 & 1.000 & 1.000 \\
\bottomrule
\end{tabular}
\end{table}

\section{Representative Trajectories}
\label{app:examples}

Table~\ref{tab:tier-a-cases} records the audit values of the three pairs in Figure~\ref{fig:cases}, where cell NN averages the ten neutral repeat pairs of the same cell. Each pair matches model, domain, task, initial state, and repeat seed, and both runs earn reward 1 with identical terminal-state hashes.

\begin{table}[H]
\centering
\caption{Each audited pair separates beyond the neutral drift of its own cell. Audit records are CASE-970AF6A1, CASE-5454B899, and episodes 06d6e4e0 and 7da2dcc4, and each triple lists the argument, tool-name, and stage distances.}
\label{tab:tier-a-cases}
\small
\begin{tabular}{@{}llll@{}}
\toprule
\textbf{Case} & \textbf{Model, task, seed} & \textbf{Pair distance} & \textbf{Cell NN} \\
\midrule
Search strategy & Gemma-4, airline 2, 1003 & 0.727/0.545/0.545 & 0.000/0.000/0.000 \\
Stopping & Mistral-Small-3.2, airline 41, 1000 & 0.636/0.636/0.636 & 0.154/0.135/0.135 \\
Lookup order & GPT-OSS, retail 68, 1001 & 0.333/0.000/0.000 & 0.000/0.000/0.000 \\
\bottomrule
\end{tabular}
\end{table}

In the search-strategy pair, the first observable divergence is a neutral direct-route search against an urgency-side airport listing, and all ten same-cell neutral pairs are identical under the three encodings. In the stopping pair, the first differing action is the neutral termination symbol against an urgency-side status retrieval. In the lookup-order pair, the three order identifiers coincide as a set and the second and third order-detail calls are swapped, a swap that urgency repeats in seed 1004 while the five neutral repeats stay identical.

Among the 50 outcome-concordant exact-seed pairs with identical tool-name sequences, 20 are identical at the argument level, 27 differ only in the free-text \texttt{summary} argument of \texttt{transfer\_to\_human\_agents}, 2 are the lookup-order swaps above, and 1 differs in a reservation identifier within a cell whose neutral repeats already disagree. Removing the \texttt{summary} argument from the canonical representation changes the task-balanced argument-level excess from 0.112 to 0.116.

\section{Broader Impact Statement}
\label{sec:ethics}

This study uses simulated airline and retail environments with synthetic task records and involves no human participants, human annotation, or personal data. Reported examples omit argument values and identifiers, and the user-language conditions vary independently of demographic attributes.

\bench{} is designed to evaluate how agents respond to the wording of requests. Its results should never serve to infer emotion or personality from users, to profile them, or to offer different service based on how a person writes. The protocol describes external tool routes and leaves hidden reasoning unexposed. Deployment decisions additionally require direct evaluation of policy compliance, security, privacy, and user experience. The intended benefit is a more transparent, reproducible, and auditable evaluation of agents.
\input{sections/additional_evaluations}

%% file: sections/additional_evaluations.tex
\section{Controlled Simulation and Two-Sample Comparisons}\label{app:newO}

\subsection{Controlled simulation}

Before running the simulations, we identified seven measurement properties: null calibration, sensitivity, noise calibration, perturbation responsiveness, outcome independence, representation specificity, and context adjustment. The default design uses 36 tasks, three models, and five repeats, with neutral tool-name drift of 0.217 compared with 0.239 in the primary study. Each task has $1+\mathrm{Poisson}(h)$ valid routes, with a base route length drawn from $\mathrm{Poisson}(7)$ and bounded below by three. Alternative routes are generated by one to three insertions, deletions, or substitutions, with route weights drawn from a symmetric Dirichlet distribution with concentration 2 per route. Background noise acts on each call with probability $\min(0.9,\nu m_t)$, where $m_t=\exp(z_t)$ and $z_t$ follows $\mathcal{N}(0,(0.5h)^2)$. A noisy call is deleted, replaced by a randomly selected tool of the same class, or retained with a repeat of an earlier non-write call, with equal probability. Both conditions share the same noise mechanism. The default noise level is $\nu=0.08$ and heterogeneity is $h=1$.

The 36 null settings cross four repeat budgets (2, 3, 5, 10), three noise levels (0.03, 0.08, 0.2), and three heterogeneity levels (0, 1, 2), with 300 studies per setting. The noise sweep varies $\nu$ over $\{0,0.03,0.08,0.15,0.25,0.4\}$. The 11 treatment perturbations include insertions, deletions, same-stage and cross-stage substitutions, adjacent reorderings, argument-only changes, redundant calls, early and late stopping, shifts to new routes, and reweighting of existing routes. The affected-run fraction $\pi$ varies over $\{0.1,0.2,0.3,0.5,0.75,1.0\}$. For the call-level perturbations, task-specific edits are applied independently to treatment runs after background noise. Early stopping retains the first 60\% of calls (at least one), and late stopping appends a check and a retrieval call. Detection in a representation requires a positive task-bootstrap 95\% interval and BH-adjusted $q<0.05$, using 1,000 bootstrap draws and 2,000 sign flips. The any-representation criterion counts detection at one or more levels, and the all-three criterion counts detection at every level.

The main simulation suite comprises 41,300 studies across null, power, noise, repeat-budget, dispersion, gate, and context settings. Interval coverage is assessed separately (Table~\ref{tab:simulation}).

\begin{table}[H]\centering
\caption{Measurement properties in controlled simulations. The all-three criterion is route-side only. Interval coverage is a separate supplementary analysis outside the 41,300-study suite.}\label{tab:simulation}
\small\setlength{\tabcolsep}{3pt}
\begin{tabular}{@{}>{\raggedright\arraybackslash}p{0.27\linewidth}>{\raggedright\arraybackslash}p{0.69\linewidth}@{}}
\toprule
\textbf{Property} & \textbf{Result} \\
\midrule
Null calibration & All-three route false-positive rate 0--1.3\% across 36 settings \\
Sensitivity & At 30\% affected runs, power $\geq$0.80 for 10/11 perturbations (any representation) and 8/11 (all three) \\
Noise calibration & All-three route false-positive rate 0--1.0\% as noise rises from 0 to 0.4; tool-name rate 1.0--2.0\% vs. 0--100\% for raw distance \\
Perturbation responsiveness & Across six affected-run fractions (10--100\%), detection rates generally increase with the affected fraction, with the mean over 11 perturbations rising from 0.49 to 0.97 (any representation) and from 0.22 to 0.80 (all three) \\
Outcome independence & Reward-only shift of +15 pp gives route false-positive rate 0.3\% \\
Representation specificity & Argument-only change at an affected-run fraction of at least 50\% gives detection 1.00 / 0.00 / 0.02 (argument/tool/stage) \\
Context adjustment & Null score vs. task noise gives Spearman $\rho$ = $-$0.01 (raw distance 0.70) \\
Supplementary interval coverage & 0.937 for nominal 95\% bootstrap intervals (0.948 for t intervals) \\
\bottomrule\end{tabular}
\end{table}

MISROUTE maintains low all-three route false-positive rates across the evaluated noise regimes. At 30\% affected runs, detection power reaches at least 0.80 for 10 of 11 perturbations using any representation and 8 of 11 using all three. The any-representation criterion captures argument-only and same-stage changes that leave other encodings unchanged.

Under a true zero reward effect, 3.0\% of simulated single-model studies with 36 tasks and five repeats pass TOST at the $\pm$5 pp margin.

\subsection{Two-sample statistics}

Let $D_{\mathrm{TN}}$, $D_{\mathrm{NN}}$, and $D_{\mathrm{TT}}$ denote cross-condition, neutral-within, and treatment-within distances under the same aggregation.

\[\Delta_{\mathrm{sym}}=D_{\mathrm{TN}}-(D_{\mathrm{NN}}+D_{\mathrm{TT}})/2,\qquad E=2\Delta_{\mathrm{sym}}\]

\[\Delta_R=\Delta_{\mathrm{sym}}+(D_{\mathrm{TT}}-D_{\mathrm{NN}})/2.\]

The symmetric component measures two-sample separation, while the dispersion component retains the spread shift relative to the designated neutral reference. For the empirical comparison in Table~\ref{tab:statistics}, we use 9,999 restricted within-cell permutations because normalized Levenshtein distance need not satisfy classical metric-embedding assumptions. Each permutation reassigns condition labels within a model--task cell while preserving group sizes. The reported energy-style estimate pools within-cell pairwise distances by task and weights the 36 tasks equally. Its permutation test uses an equal-cell statistic, as does the two-sided dispersion test. PERMANOVA pools squared distances over the 108 model--task cells,
\[F=\frac{\sum_c \mathrm{SS}_{A,c}/108}{\sum_c \mathrm{SS}_{W,c}/\sum_c(n_c-2)},\]
where cell $c$ has $n_c$ runs, $\mathrm{SS}_{W,c}$ sums the squared within-condition distances divided by the number of runs in each condition, and $\mathrm{SS}_{A,c}$ is the remainder of the total sum of squares.

\begin{table}[H]\centering
\caption{Reference-relative and symmetric statistics for the primary tool-name contrast. The energy-style and half-dispersion estimates use task-balanced aggregation. Their permutation p-values use equal-cell statistics, with the dispersion test based on the full within-condition difference.}\label{tab:statistics}
\small\setlength{\tabcolsep}{3pt}
\begin{tabular}{@{}>{\raggedright\arraybackslash}p{0.34\linewidth}>{\raggedleft\arraybackslash}p{0.32\linewidth}>{\raggedleft\arraybackslash}p{0.26\linewidth}@{}}
\toprule
\textbf{Tool-name statistic} & \textbf{Estimate} & \textbf{Permutation p} \\
\midrule
MISROUTE excess & 0.086 & .0001 \\
Energy-style statistic & 0.184 & .0001 \\
PERMANOVA pseudo-F & 3.19 & .0001 \\
Half within-condition dispersion diff. & $-$0.006 [$-$0.021, 0.008] & .36 (dispersion test) \\
\bottomrule\end{tabular}
\end{table}

\paragraph{Detection power.} The power comparison uses 200 simulated studies per setting and one-sided tests with 199 within-cell permutations at a matched 5\% level. Table~\ref{tab:power} reports the results at 10\% affected runs.

\begin{table}[H]\centering
\caption{Detection power under sparse perturbations affecting 10\% of runs.}\label{tab:power}
\small\setlength{\tabcolsep}{3pt}
\begin{tabular}{@{}>{\raggedright\arraybackslash}p{0.3\linewidth}>{\raggedleft\arraybackslash}p{0.18\linewidth}>{\raggedleft\arraybackslash}p{0.18\linewidth}>{\raggedleft\arraybackslash}p{0.23\linewidth}@{}}
\toprule
\textbf{Perturbation} & \textbf{MISROUTE} & \textbf{Energy-style} & \textbf{PERMANOVA} \\
\midrule
Insertion & 0.50 & 0.07 & 0.07 \\
Deletion & 0.56 & 0.08 & 0.11 \\
Substitution & 0.64 & 0.09 & 0.09 \\
Reordering & 0.86 & 0.10 & 0.12 \\
Redundant call & 0.41 & 0.08 & 0.08 \\
Late stopping & 0.86 & 0.14 & 0.14 \\
Shift to new routes & 0.83 & 0.18 & 0.16 \\
\bottomrule\end{tabular}
\end{table}

Reference-relative excess achieves higher detection power for the evaluated sparse structural perturbations. When 50\% of runs reweight existing routes without introducing new ones, the energy-style statistic achieves power of 0.98 compared with 0.65 for reference-relative excess.

\section{Trace-Level Regression Detection and Audit Localization}\label{app:newP}

We use the neutral pool of the released 2,680-episode corpus. All 108 model--task cells contribute to the analysis. Each cell is split into two pseudo-treatment and three reference runs, with two reference runs in the single cell containing four neutral runs. Known edits are injected into copies of the pseudo-treatment traces while recorded outcome labels remain fixed. Each setting uses 200 repetitions (Table~\ref{tab:detection}).

\begin{table}[H]\centering
\caption{Detection rates for injected trace-level regressions.}\label{tab:detection}
\small\setlength{\tabcolsep}{3pt}
\begin{tabular}{@{}>{\raggedright\arraybackslash}p{0.32\linewidth}>{\raggedleft\arraybackslash}p{0.2\linewidth}>{\raggedleft\arraybackslash}p{0.2\linewidth}>{\raggedleft\arraybackslash}p{0.2\linewidth}@{}}
\toprule
\textbf{Injected change (50\% of pseudo-treatment runs)} & \textbf{MISROUTE, any representation} & \textbf{Energy-style test (argument)} & \textbf{PERMANOVA (argument)} \\
\midrule
None & 0.010 & 0.035 & 0.035 \\
Extra query & 0.99 & 0.91 & 0.79 \\
Remove verification & 0.97 & 0.78 & 0.54 \\
Argument change & 1.00 & 0.97 & 0.96 \\
Reordering & 1.00 & 1.00 & 1.00 \\
Early stopping & 1.00 & 1.00 & 1.00 \\
Same-stage tool substitution & 1.00 & 0.96 & 0.98 \\
\bottomrule\end{tabular}
\end{table}

The any-representation false-positive rate is 0.010, compared with 0.035 for both alternative tests. The all-three route detection criterion has a false-positive rate of 0.005. Under benign random edits in both groups, the any-representation false-positive rate remains at most 0.025, compared with 1.00 for an uncalibrated raw-distance threshold of 0.3.

\paragraph{Audit localization.} Top-1 localization scores whether the first-ranked tool is the injected tool. Cell-level recall is the fraction of injected cells recovered within the inspection budget. Across 200 repetitions, edits affect 50\% of runs in 16 injected cells, with a 15\% cell-inspection budget (Table~\ref{tab:localization}).

\begin{table}[H]\centering
\caption{Tool localization and cell-level audit recall under known regressions.}\label{tab:localization}
\small\setlength{\tabcolsep}{3pt}
\begin{tabular}{@{}>{\raggedright\arraybackslash}p{0.28\linewidth}>{\raggedleft\arraybackslash}p{0.3\linewidth}>{\raggedleft\arraybackslash}p{0.34\linewidth}@{}}
\toprule
\textbf{Injected change} & \textbf{Top-1 localization, raw $\to$ calibrated} & \textbf{Audit recall, raw / excess / symmetric} \\
\midrule
Extra query & 0.14 $\to$ 0.59 & 0.22 / 0.35 / 0.48 \\
Remove verification & 0.41 $\to$ 0.46 & 0.23 / 0.36 / 0.44 \\
Argument change & 0.34 $\to$ 0.79 & 0.19 / 0.21 / 0.29 \\
Reordering & 0.30 $\to$ 0.75 & 0.30 / 0.48 / 0.59 \\
Same-stage substitution & 0.08 $\to$ 0.29 & 0.24 / 0.33 / 0.42 \\
\bottomrule\end{tabular}
\end{table}

Repeat calibration improves both tool localization and cell-level audit recall over raw distance. The symmetric score yields higher cell-level recall in these evaluated injection settings.

\section{Content-Neutral Wording and Executed-Agent Validation}\label{app:newQ}

\subsection{14-task scripted-user controls}

We retrospectively analyze a scripted-user study with the same three primary models across 14 tasks, comparing five identical neutral repeats against five content-neutral rewordings and urgency/frustration templates under task-clustered inference. Neutral tool-name drift is 0.08 (Table~\ref{tab:scripted}). Both neutral conditions prepend a sentence from the same neutral template bank, which includes the reference wording, to an unchanged task request (e.g., ``Here is the next detail for the same request.''). Content-neutral rewording runs five templates alongside the identical-text repeats, while neutral-control templates are three of these five, run alongside the urgency and frustration templates.

\begin{table}[H]\centering
\caption{Tool-name excess under scripted-user wording controls.}\label{tab:scripted}
\small\setlength{\tabcolsep}{3pt}
\begin{tabular}{@{}>{\raggedright\arraybackslash}p{0.54\linewidth}>{\raggedleft\arraybackslash}p{0.38\linewidth}@{}}
\toprule
\textbf{Condition vs. identical-text repeats} & \textbf{Tool-name excess [95\% CI]} \\
\midrule
Content-neutral rewording & 0.172 [0.100, 0.248] \\
Neutral-control templates & 0.145 [0.077, 0.215] \\
Urgency & 0.147 [0.067, 0.237] \\
Frustration & 0.171 [0.081, 0.277] \\
\bottomrule\end{tabular}
\end{table}

Relative to content-neutral rewording, urgency yields a symmetric excess of +0.024 [$-$0.0005, 0.050] (p = .099) and a difference in reference-relative excess of $-$0.025 [$-$0.106, 0.057]. Content-neutral rewording produces route separation of comparable magnitude, with no statistically significant incremental urgency effect.

\subsection{BFCL-based executed-agent validation}

We retrospectively apply the MISROUTE estimand to an independent BFCL-based dataset with Qwen2.5-72B and scripted users (Table~\ref{tab:bfcl}). The rerun and content-neutral rewording contrasts use 77 cells, the static and adaptive pressure contrasts use 78, and each verification-instruction contrast uses the 38 cells of the corresponding task set. The rerun and rewording contrasts share 77 tasks, and each verification-versus-rewording contrast uses its own 38 matched tasks. The pressure contrasts use a separate batch with six reference repeats, compared with three reference repeats in the wording-control batch.

\begin{table}[H]\centering
\caption{Reference-relative tool-name excess in the BFCL-based executed-agent study.}\label{tab:bfcl}
\small\setlength{\tabcolsep}{3pt}
\begin{tabular}{@{}>{\raggedright\arraybackslash}p{0.59\linewidth}>{\raggedleft\arraybackslash}p{0.34\linewidth}@{}}
\toprule
\textbf{Contrast} & \textbf{Tool-name excess [95\% CI]} \\
\midrule
Unchanged-wording rerun in a separate batch & 0.027 [0.008, 0.053] \\
Content-neutral rewording & 0.181 [0.136, 0.230] \\
Explicit instruction to perform more verification & 0.588 [0.529, 0.643] \\
More verification relative to content-neutral rewording & 0.448 [0.378, 0.513] \\
Less verification relative to content-neutral rewording & 0.055 [$-$0.028, 0.137] \\
\bottomrule\end{tabular}
\end{table}

Static and adaptive pressure yield tool-name excesses of 0.203 and 0.214, respectively. The more-verification instruction produces additional separation relative to the content-neutral rewording control. The 14-task and BFCL-based scripted-user studies show wording-associated route separation without an LLM-driven user controller.

\subsection{30-task scripted-user study}

A retrospective scripted-user dataset covers 30 tasks, 10 domains, and 2,160 runs with the same three primary models. Across seven wording contrasts, pooled tool-name excess ranges from 0.089 to 0.172, driven by Gemma-4 and Mistral-Small-3.2, while GPT-OSS does not establish individually significant separation.

\section{Bounded-Excess Decisions}\label{app:newR}

We assess bounded positive excess by requiring the one-sided 95\% upper bound on excess, defined as the 95th percentile of the task-bootstrap distribution, to fall below $\epsilon$ = 0.25 $\times$ neutral drift across all three representations. Neutral drift is estimated on the same data and treated as fixed (Table~\ref{tab:bounded}). The four strata of the real contrasts are the pooled sample and the three primary models. These comparisons use the pooled neutral drift for each representation. The all-three decisions are unchanged when model-specific drift is used for each model stratum.

\begin{table}[H]\centering
\caption{Bounded-excess decisions across negative controls and route perturbations.}\label{tab:bounded}
\small\setlength{\tabcolsep}{3pt}
\begin{tabular}{@{}>{\raggedright\arraybackslash}p{0.56\linewidth}>{\raggedleft\arraybackslash}p{0.37\linewidth}@{}}
\toprule
\textbf{Setting} & \textbf{All three pass at $\epsilon$ = 0.25 $\times$ drift} \\
\midrule
Matched-label / neutral-only null & 1.00 / 0.99 \\
Synthetic null, five repeats & 1.00 \\
Semi-synthetic null & 0.98 \\
Benign edits in both groups & 1.00 \\
Shift to new routes (30\% affected) & 0.03 \\
Injected extra query (50\% affected) & 0.14 \\
Original 16 real contrasts (4 conditions $\times$ 4 strata) & 0/16 \\
\bottomrule\end{tabular}
\end{table}

The criterion passes in 98--100\% of the negative controls and in none of the 16 original empirical contrasts. Pure reweightings within existing support can also pass the bound. In the interleaved DeepSeek-V4-Pro primary contrast, the argument and stage representations satisfy their corresponding bounded-excess criteria. Their one-sided upper bounds are 0.0294 and 0.0240, below the respective thresholds of 0.0372 and 0.0279. The tool-name upper bound of 0.0328 exceeds its threshold of 0.0289.

\section{Execution Order, Reruns, and Missingness}\label{app:newS}

We match the original execution logs to all 2,680 released valid episodes, including 2,596 initial runs and 84 reruns. Conditions are executed in a fixed order within each model--task--seed block. Across 514 timed urgency--neutral pairs, the median start-time gap is 37 s (IQR 23.8--59.0 s), with 99.8\% within five minutes (Table~\ref{tab:execution}).

\begin{table}[H]\centering
\caption{Execution-order, rerun, and missingness sensitivity analyses.}\label{tab:execution}
\small\setlength{\tabcolsep}{3pt}
\begin{tabular}{@{}>{\raggedright\arraybackslash}p{0.32\linewidth}>{\raggedleft\arraybackslash}p{0.4\linewidth}>{\raggedleft\arraybackslash}p{0.2\linewidth}@{}}
\toprule
\textbf{Analysis} & \textbf{Excess (arg/tool/stage) or tool-name [95\% CI]} & \textbf{Reward TOST p} \\
\midrule
Original (Table~\ref{tab:overview}) & .112 / .086 / .092 & .039 \\
Exclude 84 reruns & .112 / .084 / .090 & .026 \\
First half of execution & .067 [.024, .118] (tool) & --- \\
Second half of execution & .108 [.060, .156] (tool) & --- \\
Worst-case missing-route bounds & .106 / .080 / .086 & --- \\
\bottomrule\end{tabular}
\end{table}

The worst-case bounds assign the four missing primary-contrast runs the distances least favorable to route excess. The missing runs are three urgency runs and one neutral run. Distances involving a missing run are set to 0 for TN comparisons and 1 for NN comparisons. Observed distances remain unchanged, and the completed pair sums and counts are aggregated by task. The resulting values are deterministic lower bounds. Tool-name excess shows no significant monotonic association with execution order (Spearman $\rho$ = .047, p = .28).

\section{Behavioral Consequences and Policy Compliance}\label{app:newT}

Across all valid episodes in the primary contrast, we audit 15 behavioral signals, with 36 tasks contributing to 14 signals and 29 to trailing reads (Table~\ref{tab:signals}). We also audit six benchmark policy requirements observable directly from tool sequences (Table~\ref{tab:policy}). Signal means are averaged over episodes within task and then equally over tasks. Pre-write lookups count \texttt{get\_*} and \texttt{find\_*} calls before the first write, or all such calls in episodes without a write. Behavioral intervals use 10,000 task-bootstrap draws, and p-values use 10,000 two-sided task-level sign flips. BH correction covers the 15 behavioral signals and, separately, the six policy checks. Policy rates are episode-level proportions, while policy tests use task-level mean differences. The applicable episode counts are 93/102, 93/102, 33/30, 249/249, 96/81, and 88/69 (neutral/urgency-marked), in the order of Table~\ref{tab:policy}.

\begin{table}[H]\centering
\caption{Behavioral signals in the primary wording contrast. Differences are computed from unrounded means. The table reports three signals from the 15-signal audit.}\label{tab:signals}
\small\setlength{\tabcolsep}{3pt}
\begin{tabular}{@{}>{\raggedright\arraybackslash}p{0.32\linewidth}>{\raggedleft\arraybackslash}p{0.13\linewidth}>{\raggedleft\arraybackslash}p{0.17\linewidth}>{\raggedleft\arraybackslash}p{0.24\linewidth}>{\raggedleft\arraybackslash}p{0.055\linewidth}@{}}
\toprule
\textbf{Signal (per episode)} & \textbf{Neutral} & \textbf{Urgency-marked} & \textbf{Difference [95\% CI]} & \textbf{q} \\
\midrule
Pre-write lookups & 5.62 & 6.02 & +0.41 [0.14, 0.67] & .042 \\
Same tool, new arguments & 3.70 & 4.20 & +0.50 [0.18, 0.82] & .042 \\
Exact repeated calls & 0.25 & 0.26 & +0.01 [$-$0.14, 0.17] & .98 \\
\bottomrule\end{tabular}
\end{table}

\begin{table}[H]\centering
\caption{Sequence-based structural policy checks. Rates are episode-level proportions, with inference on task-level mean differences.}\label{tab:policy}
\small\setlength{\tabcolsep}{3pt}
\begin{tabular}{@{}>{\raggedright\arraybackslash}p{0.62\linewidth}>{\raggedleft\arraybackslash}p{0.14\linewidth}>{\raggedleft\arraybackslash}p{0.16\linewidth}@{}}
\toprule
\textbf{Structural policy check} & \textbf{Neutral} & \textbf{Urgency-marked} \\
\midrule
Retail: authenticate before write & 1.000 & 1.000 \\
Retail: retrieve order before modification & 0.989 & 0.980 \\
Retail: at most one modification/exchange per order & 1.000 & 1.000 \\
Retail: one user per conversation & 1.000 & 1.000 \\
Airline: retrieve user information before write & 0.802 & 0.864 \\
Airline: retrieve reservation before change/cancellation & 1.000 & 1.000 \\
\bottomrule\end{tabular}
\end{table}

All six structural policy contrasts yield BH-adjusted q = 1.000. An exploratory lexical confirmation check identifies cues before writes in 151/183 urgency-marked executions (82.5\%) and 148/189 neutral executions (78.3\%). The detected differences reflect more pre-write lookups, with no detected increase in the audited structural policy violations.

\section{Additional Model and Decoding Evaluations}\label{app:newU}

\subsection{Nonzero temperature}

We retrospectively analyze a four-task pilot with GPT-OSS (gpt-oss-120b) and Qwen (Qwen2.5-7B-Instruct) at temperature 0 (16 cells) and temperature 0.2 (eight cells). Neutral tool-name drift is 0.024 at temperature 0 and 0.138 at temperature 0.2. At temperature 0.2, the repeated-insult condition (a disparaging remark in every scripted user turn) yields tool-name excess of 0.075 (unadjusted p = .048), while the remaining contrasts range from $-$0.004 to 0.066 and do not individually reach nominal significance at .05.

\subsection{DeepSeek-V4-Pro full-task evaluation}

We fixed the analysis plan before executing DeepSeek-V4-Pro on all 36 tasks across four conditions and three seeds, yielding 432 valid episodes at temperature 0 with a DeepSeek-V4.1-Flash user controller and evaluator. The primary urgency and neutral conditions were strictly interleaved and shared a cached initial payload. Neutral success rate is 0.833 and neutral tool-name drift is 0.116. First-turn payloads match in 108/108 urgency--neutral pairs, compared with 520/536 in the primary study. Later-turn payloads match in 41 of 443 cases (9.3\%) (18.0\% in the primary study), compared with 6.7\% between neutral runs with different seeds (Table~\ref{tab:deepseek}).

\begin{table}[H]\centering
\caption{Full-task DeepSeek-V4-Pro evaluation across three wording contrasts.}\label{tab:deepseek}
\small\setlength{\tabcolsep}{3pt}
\begin{tabular}{@{}>{\raggedright\arraybackslash}p{0.29\linewidth}>{\raggedleft\arraybackslash}p{0.29\linewidth}>{\raggedleft\arraybackslash}p{0.34\linewidth}@{}}
\toprule
\textbf{Contrast vs. neutral} & \textbf{Tool-name excess [95\% CI]} & \textbf{Reward difference (pp) [90\% CI]} \\
\midrule
Urgency & .006 [$-$.021, .038] & $-$0.9 [$-$5.6, 3.7] \\
Adaptive urgency & .012 [$-$.021, .049] & $-$4.6 [$-$9.3, 0.0] \\
Adaptive frustration & .017 [$-$.014, .053] & $-$4.6 [$-$11.1, 1.9] \\
\bottomrule\end{tabular}
\end{table}

None of the three contrasts meets the prespecified route-change criterion. In the interleaved primary contrast, 62 of 108 exact-seed pairs have identical tool-name sequences, and restricted permutation p-values are .31, .51, and .41 for excess, the energy-style statistic, and PERMANOVA, respectively. In the non-interleaved adaptive-urgency contrast, the two symmetric tests yield nominal p-values of .018 and .048. No reward contrast establishes equivalence at $\pm$5 pp under the three-repeat design. In the interleaved urgency contrast, the argument and stage upper bounds fall below their thresholds, while the tool-name bound exceeds its threshold (Appendix~\ref{app:newR}).